\documentclass[10pt,twocolumn,letterpaper]{article}

\usepackage[pagenumbers]{cvpr} 

\usepackage{microtype}
\usepackage[bottom]{footmisc}

\definecolor{cvprblue}{rgb}{0.21,0.49,0.74}
\usepackage[pagebackref,breaklinks,colorlinks,allcolors=cvprblue]{hyperref}
\usepackage{algorithm}
\usepackage{algpseudocode}
\usepackage{booktabs}
\usepackage{multirow}
\usepackage{colortbl}

\definecolor{BestColor}{RGB}{190,225,245}
\definecolor{SecondColor}{RGB}{225,239,249}
\definecolor{GroupGray}{RGB}{125,125,125}
\definecolor{LineGray}{RGB}{215,220,226}

\newcommand{\best}[1]{%
    \cellcolor{BestColor}\textbf{#1}%
}
\newcommand{\second}[1]{%
    \cellcolor{SecondColor}#1%
}

\newcommand{\upchg}[1]{%
    \textcolor{black!65}{\tiny$\uparrow$#1\%}%
}
\newcommand{\downchg}[1]{%
    \textcolor{black!65}{\tiny$\downarrow$#1\%}%
}
\newcommand{\bestup}[1]{%
    \textcolor{red}{\tiny\textbf{$\uparrow$#1\%}}%
}
\newcommand{\bestdown}[1]{%
    \textcolor{red}{\tiny\textbf{$\downarrow$#1\%}}%
}

\newcommand{\chgdown}[1]{%
    \textcolor{black!60}{\scriptsize$\downarrow$#1\%}%
}
\newcommand{\gainup}[1]{%
    \textcolor{red}{\scriptsize\textbf{$\uparrow$#1\%}}%
}
\newcommand{\gaindown}[1]{%
    \textcolor{red}{\scriptsize\textbf{$\downarrow$#1\%}}%
}
\newcommand{\base}[1]{%
    \textcolor{black!50}{\scriptsize(#1\%)}%
}

\def\confName{CVPR}
\def\confYear{2027}

\title{RSPrune: Removal-Sensitivity-Guided Visual Token Pruning for Ultra-High-Resolution Remote Sensing MLLMs}
\author{%
Sihang Zhao$^{1,}$\thanks{Equal contribution.}\quad
Chengjie Jiang$^{2,*}$\quad
Jing Li$^{1,*,\dagger}$\quad
Yunqi Zhou$^{3}$\quad
Jiafeng Yan$^{4}$\quad
Jonathan Li$^{1,5,}$\thanks{Corresponding authors.}\\
$^{1}$East China Normal University\quad
$^{2}$Tsinghua University\quad
$^{3}$Zhejiang University\\
$^{4}$Central University of Finance and Economics\quad
$^{5}$University of Waterloo
}

\begin{document}

\raggedbottom
\maketitle
\begin{abstract}
Processing ultra-high-resolution remote sensing images with multimodal large language models incurs substantial computational overhead due to long visual token sequences.
Existing pruning methods typically discard visual tokens after encoding to reduce the cost of downstream reasoning.
For ultra-high-resolution inputs, the full prefilling stage remains time-consuming.
Pruning at an intermediate encoder layer could reduce this cost.
However, removing visual tokens at this stage may disrupt subsequent feature interactions.
To investigate this challenge, we conduct a layer-wise group-removal analysis and uncover three key observations.
(1) Text--vision relevance alone can overlook visual groups whose removal substantially affects subsequent feature encoding.
(2) These removal-sensitive groups often correspond to important task-relevant visual regions.
(3) Their relative removal sensitivity exhibits strong consistency across layers.
Motivated by these observations, we propose \textbf{RSPrune}, a training-free method for \textbf{R}emoval-\textbf{S}ensitivity-guided visual token pruning at an intermediate ViT layer.
Specifically, it simulates group removal to estimate query-conditioned removal sensitivity, which then guides token selection.
We further formulate fixed-budget selection as a spatially constrained evidence coverage problem, jointly preserving semantic relevance and removal-sensitive contextual information.
Compared with unpruned Qwen3-VL-8B, RSPrune improves average accuracy across three datasets from 41.6\% to 47.1\%.
On XLRS-Bench, RSPrune prunes 80\% of visual tokens, achieving a $6.43\times$ inference speedup and reducing FLOPs by 55.8\% relative to the same baseline.
The \href{https://github.com/sihang-ok/RSPrune.git}{code} and
\href{https://sihang-ok.github.io/RSPrune/}{project page} have been open-sourced.
\vspace{-10pt}
\end{abstract}

\section{Introduction}
\label{sec:intro}

Ultra-high-resolution (UHR) remote sensing images provide rich,
fine-grained visual evidence for complex visual \mbox{question} answering (VQA)~\citep{wang2025xlrs,luo2025lrs,wang2026textbeforevision,jiang2026rs,
zhou2026geofoundationsurvey}.
Recent remote sensing foundation models~\citep{kuckreja2024geochat,pang2025vhm,soni2025earthdial} have made significant progress in
understanding and reasoning over remote sensing imagery.
However, processing UHR images with these models generates
excessively long visual token sequences, resulting in substantial
computational and memory overhead~\citep{wang2025geollava,dang2026uhrbat}.
\begin{figure}[!t]
    \centering
    \includegraphics[width=\linewidth]{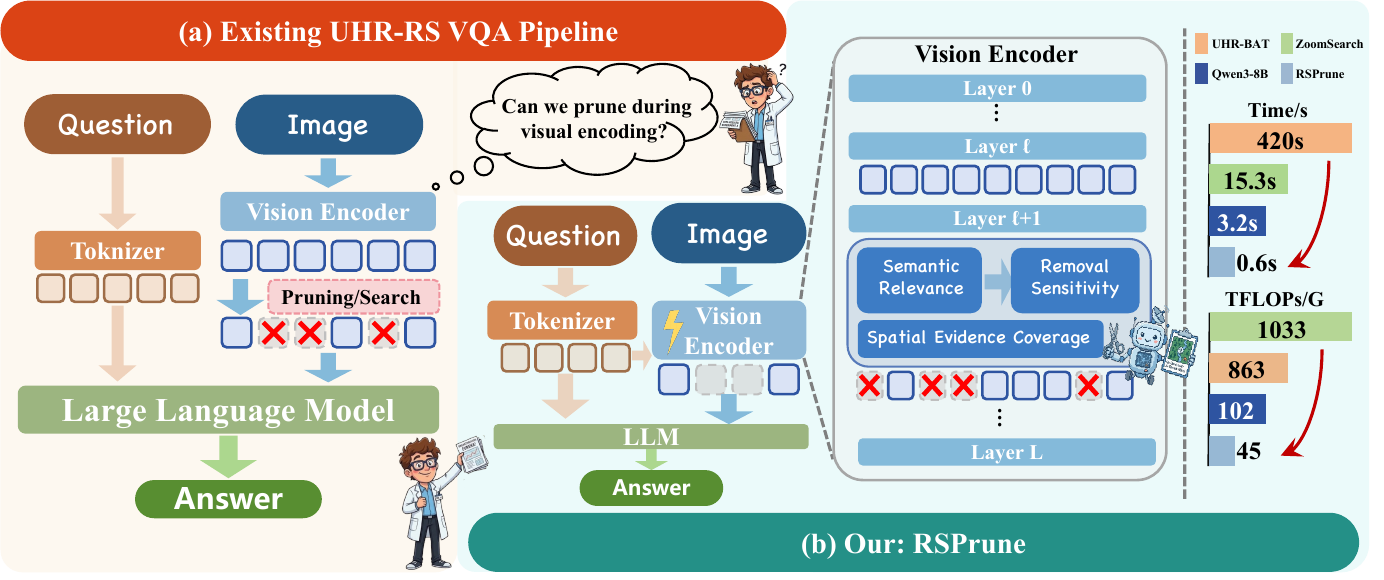}
    \caption{Motivation for intermediate-layer pruning in the vision encoder.
    RSPrune prunes visual tokens after an intermediate encoder block,
    reducing computation in the remaining blocks.}
    \label{fig:pruning_overview}
\end{figure}
Existing approaches to UHR remote sensing VQA broadly fall into three
categories. \textit{Visual search} locates question-relevant evidence by
evaluating candidate local regions~\citep{zhou2025zoomsearch,ma2026weaveearth}.
Repeated checks can improve answer accuracy at the cost of additional
inference time. \textit{Tool-based exploration} similarly uses visual tool
calls, potentially over multiple rounds, to gather local evidence before
answering~\citep{liu2026zoomearth,wang2026geoeyes}.
\textit{Visual token pruning} uses signals from the model, such as
feature similarity and attention, to discard or merge redundant tokens.
The shorter sequence both focuses downstream attention on informative
visual evidence and reduces inference cost.
\begin{figure*}[t]
    \centering
    \includegraphics[width=\textwidth]{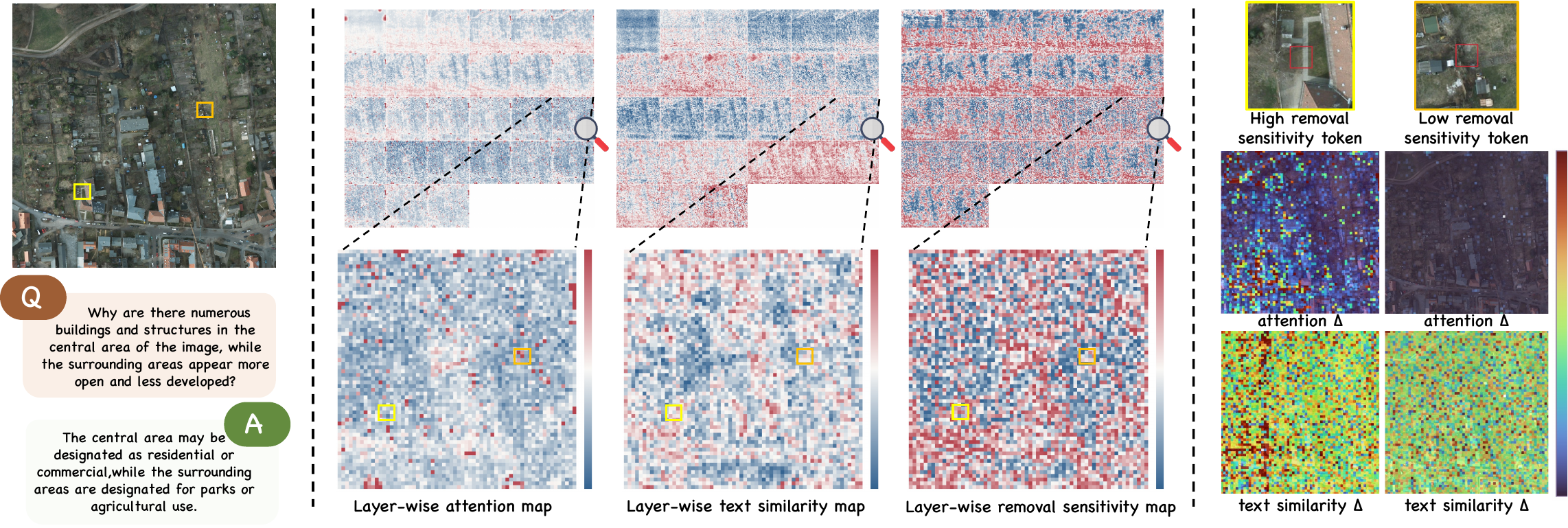}
    \caption{Layer-wise group-removal analysis.
    The left panel shows the input image and its question--answer pair.
    The center compares attention, text--vision similarity, and removal
    sensitivity across layers. The right panels compare changes in attention
    and text--vision similarity after removing groups with high and low
    removal sensitivity. Removing the high-sensitivity group produces larger
    changes in subsequent attention readouts.}
    \label{fig:shiyan}
\end{figure*}

Existing remote sensing pruning methods exploit the spatial sparsity of
informative content in UHR imagery.
GeoLLaVA-8K~\citep{wang2025geollava} clusters similar background tokens
and retains salient object tokens. UHR-BAT~\citep{dang2026uhrbat} uses
question-guided importance scores to retain informative tokens and merges
redundant tokens within regions. As illustrated in
Fig.~\ref{fig:pruning_overview}(a), both methods compress tokens after visual
encoding, so the entire visual token sequence still passes through the
vision encoder. Fully encoding these long sequences remains a major
bottleneck for UHR inputs. An intuitive way to reduce this cost is to prune
visual tokens at an intermediate encoder layer. Figure~\ref{fig:pruning_overview}(b)
shows how this shortens the sequence processed by the remaining vision blocks.

This shift raises a new question: \textit{Which visual tokens can be removed at
an intermediate encoder layer without disrupting subsequent feature
interactions?}
Existing relevance-based strategies rank tokens by how closely they
relate to the question, using signals such as text--vision similarity or
attention weights~\citep{luo2025lrs,dang2026uhrbat}.
To investigate whether these relevance scores reflect the effect of token
removal on subsequent visual encoding, we conduct a pilot study based on
layer-wise group-removal analysis.
At each ViT layer, we identify visual tokens relevant to the question
and monitor their attention outputs in the next block as we simulate
removing candidate spatial groups. The resulting changes quantify each
group's removal sensitivity.
This analysis reveals three key observations.
(1) Text--vision relevance alone can overlook visual groups whose
removal substantially affects subsequent feature encoding. As shown in
Fig.~\ref{fig:pilot}(a), text--vision similarity and removal sensitivity
have a weak Spearman rank correlation of $0.136$ across visual groups.
(2) These removal-sensitive groups often correspond to important
task-relevant visual regions. In Fig.~\ref{fig:shiyan}, removing the
high-sensitivity group causes substantial changes in attention readouts
around question-relevant regions despite its low text--vision similarity.
(3) Their relative removal sensitivity exhibits strong consistency across
layers. Figure~\ref{fig:pilot}(b) shows similar ranking patterns through
layer 20 when the layer-12 ranking is used as a reference.
These findings suggest that visual token selection should
consider not only how relevant a token is to the question,
but also how much its removal affects subsequent visual
computation.

Motivated by these observations, we propose
\textbf{RSPrune}, a training-free, removal-sensitivity-guided
visual token pruning method for UHR remote sensing MLLMs.
RSPrune prunes visual tokens at an intermediate ViT layer,
reducing the computational cost of subsequent visual encoding.
Specifically, we first estimate query-conditioned removal sensitivity by
simulating the removal of candidate visual groups in the subsequent
visual block.
The resulting sensitivity estimates provide a measure of
each group's influence on subsequent question-relevant
attention readouts and guide the token selection process.
Beyond individual token importance, effective pruning must
also preserve complementary visual evidence under a fixed
token budget.
To this end, we formulate token selection as a
spatially constrained evidence coverage problem.
Our Spatial Evidence Coverage (SEC) strategy jointly
considers semantic relevance and removal sensitivity,
while restricting evidence coverage to spatially neighboring
and feature-similar tokens.
This encourages the removal of locally redundant tokens
while preserving spatially independent visual instances
that may provide complementary evidence.

As a training-free and plug-and-play method, RSPrune improves average
accuracy across XLRS-Bench, LRS-VQA, and MME-RealWorld-RS from 41.6\% with
unpruned Qwen3-VL-8B to 47.1\%.
On XLRS-Bench, pruning 80\% of visual tokens yields a $6.43\times$ speedup
and reduces FLOPs by 55.8\%, while accuracy increases from 50.38\% to 50.79\%.
We summarize our contributions as follows:
\begin{itemize}
    \item We identify a discrepancy between semantic relevance and downstream computational influence through layer-wise group-removal analysis, motivating removal sensitivity as a complementary criterion for visual token pruning.

    \item We propose a removal-sensitivity-guided visual token pruning strategy that complements semantic relevance with query-conditioned downstream computational influence to guide token selection.

   \item We introduce Spatial Evidence Coverage (SEC), a spatially constrained token selection strategy that balances semantic relevance and removal sensitivity while preserving complementary visual evidence.

    \item We evaluate RSPrune on three UHR remote sensing benchmarks against 14 baselines. It achieves state-of-the-art average accuracy and the lowest reported inference latency. As a training-free, plug-and-play method, RSPrune consistently improves both inference efficiency and reasoning accuracy across all three evaluated MLLM backbones.
\end{itemize}




\section{Pilot Study}

\begin{figure}[!t]
    \centering
    \includegraphics[width=\linewidth]{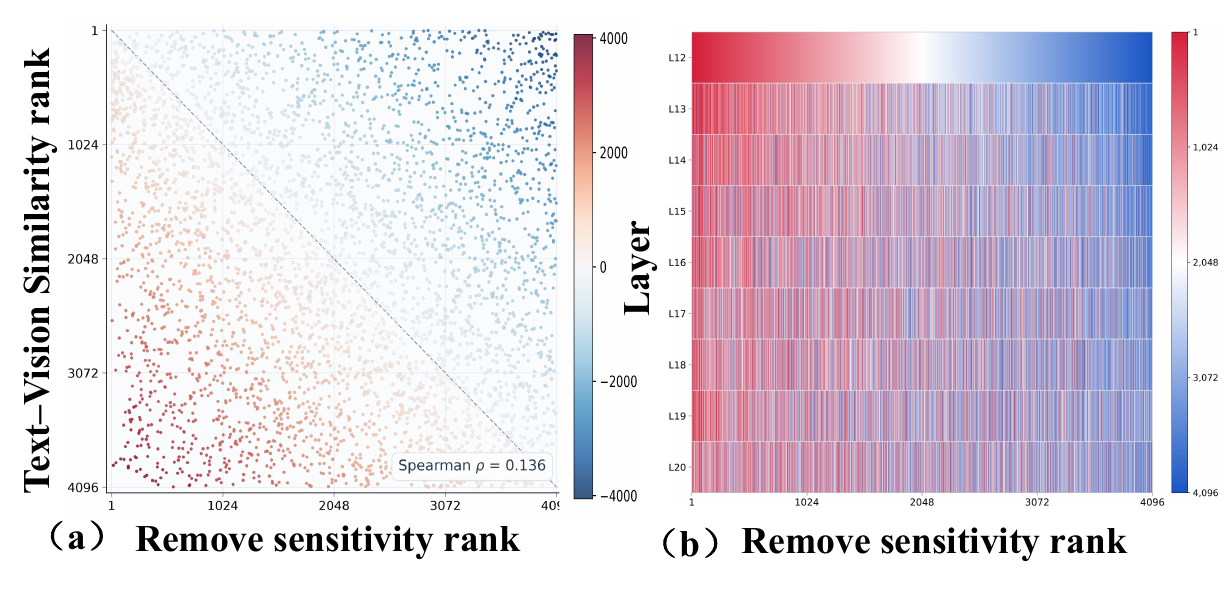}
    \caption{Discrepancy and cross-layer consistency of removal sensitivity. (a). Rank correlation between text--vision similarity and removal sensitivity. (b). layer-wise consistency of removal-sensitivity rankings from layers 12 to 20.}
    \label{fig:pilot}
\end{figure}

\textbf{Can attention and text--vision similarity reliably guide intermediate-layer pruning?}
The layer-wise maps in Fig.~\ref{fig:shiyan} show spatially dispersed
attention and shifts in text--vision similarity patterns across layers.
These shifts suggest that text--vision similarity alone is an unstable
criterion for intermediate-layer pruning.
As shown in Fig.~\ref{fig:pilot}(a), text--vision similarity and removal
sensitivity have a weak Spearman rank correlation of $0.136$ across
visual groups. This weak agreement suggests that ranking groups by
text--vision relevance alone can overlook groups whose removal substantially
affects subsequent visual encoding.

\textbf{Do highly removal-sensitive groups carry task-relevant visual evidence?}
We compare the effects of removing two representative visual groups at
layer 18, one with high text--vision similarity and low removal sensitivity
and the other with low similarity and high removal sensitivity.
As shown on the right of Fig.~\ref{fig:shiyan}, removing the low-sensitivity
group induces only minor changes in subsequent attention readouts. Removing
the high-sensitivity group substantially alters attention in the central
and lower parts of the scene, including regions that help explain the
contrast between the densely built center and the more open surroundings.
High removal sensitivity can therefore identify groups that contribute to
task-relevant visual encoding.

\textbf{Is relative removal sensitivity consistent across ViT layers?}
To examine its cross-layer stability, we track the removal-sensitivity
rankings of visual groups from layers 12 to 20, using the ranking at layer 12
as a fixed reference. As shown in Fig.~\ref{fig:pilot}(b), the rankings exhibit
consistent patterns across layers, indicating that the relative computational
influence of visual groups is largely preserved throughout intermediate visual
encoding. This stability supports using removal sensitivity to guide
intermediate-layer pruning.

\section{Related Work}

\subsection{Visual Search and Tool-based Exploration for\texorpdfstring{\\\hspace*{-1em}\phantom{.~}}{ }UHR Remote Sensing VQA}
\label{sec:rs_mllms}

Search-based methods use the question to locate informative regions in a
UHR image and assemble a compact visual input for answer
prediction~\citep{ma2026weaveearth}.
ZoomSearch~\citep{zhou2025zoomsearch} searches image patches hierarchically
and reassembles the selected patches while preserving their spatial layout.
Tool-based methods invoke external tools to crop or zoom over multiple
rounds, progressively refining the visual evidence~\citep{wang2026geoeyes}.
ZoomEarth~\citep{liu2026zoomearth} learns these actions with region-guided
rewards. Both approaches spend additional inference time selecting or
refining visual evidence to improve answer accuracy.

\subsection{Token Pruning for UHR Remote Sensing VQA}

UHR remote sensing images contain many redundant visual tokens. Token
pruning reduces this redundancy to preserve fine-grained evidence under a
limited budget.
GeoLLaVA-8K~\citep{wang2025geollava} merges redundant background
tokens and retains object tokens through Anchored Token Selection.
\citet{luo2025lrs} use a text-aware Region Focus Module to select tiles and
prune tokens over a dynamic image pyramid. UHR-BAT~\citep{dang2026uhrbat}
ranks tokens across scales by query relevance and merges redundant tokens
within regions. By shortening the visual sequence, these methods aim to
accelerate inference and focus downstream attention on informative tokens.

\subsection{Token Pruning for General VQA}
\label{sec:token_pruning}

Pruning for general VQA varies by selection criterion and model stage.
FastV~\citep{chen2024fastv} uses early decoder attention to drop weakly
attended visual tokens from later layers. Before projection,
VisionZip~\citep{yang2025visionzip} retains dominant tokens by attention and
merges contextual tokens by similarity. DivPrune~\citep{alvar2025divprune}
maximizes the minimum pairwise feature distance among projected tokens
retained at the decoder input. ZOO-Prune~\citep{kim2026zoo} combines
diversity with sensitivity to projector perturbations to prune before
prefilling. Within the vision encoder, QuietPrune~\citep{gao2026quietprune}
scores spatial groups using attention from a text-derived visual query.

\section{Method}

\begin{figure*}[t]
    \centering
    \includegraphics[width=\textwidth]{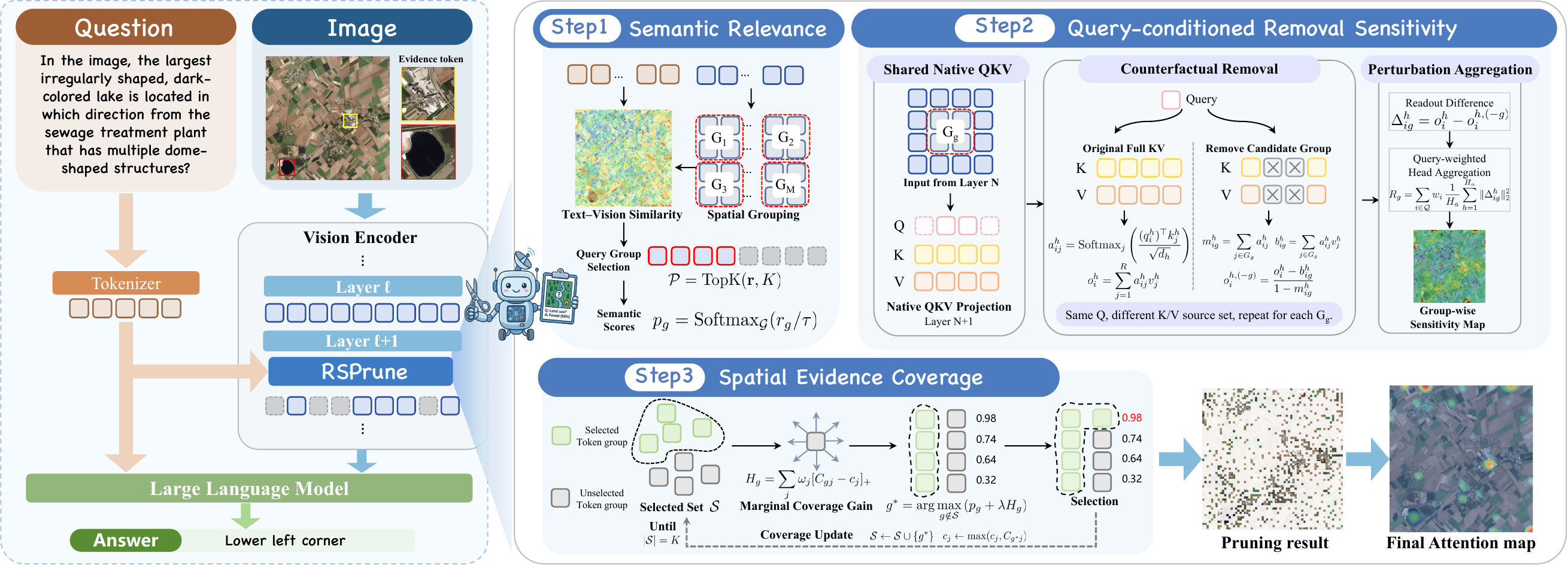}
    \caption{Overview of RSPrune.\textbf{(1) Semantic relevance.} RSPrune ranks visual groups from ViT block $\ell$ by their similarity to the question and uses patches in the top-ranked groups as queries for removal scoring.
    \textbf{(2) Query-conditioned removal sensitivity.} Using the native attention projections of block $\ell+1$, RSPrune scores each non-query group by how much its simulated removal changes the attention readouts while holding the queries fixed.
    \textbf{(3) Spatial evidence coverage.} SEC greedily selects $K$ groups by combining semantic relevance with gains in local coverage weighted by removal sensitivity. Block $\ell+1$ processes the full sequence, after which the selected groups continue through blocks $\ell+2,\ldots,L$.
    }
    \label{fig:main}
\end{figure*}

RSPrune is a training-free visual token pruning method that combines
query-conditioned removal sensitivity estimation with Spatial Evidence Coverage
(SEC), as shown in \cref{fig:main}. We specify the pruning location in
\cref{sec:overall}, define question-relevant visual queries in
\cref{sec:relevance}, and use them to estimate removal sensitivity in
\cref{sec:sensitivity}. In \cref{sec:selection}, we describe how SEC selects
visual groups under a fixed token budget.

\subsection{MLLM Architecture and Pruning}
\label{sec:overall}

We consider a frozen MLLM with a vision encoder $\mathcal V$ of $L$ Transformer blocks, a text embedding layer $\mathcal T$, a vision--language projector $\phi$, and an autoregressive Transformer decoder~\citep{li2025llavaov,dang2026uhrbat}.
For an image $I\in\mathbb{R}^{H\times W\times 3}$ and a question $x$, the dense visual features form a grid
$F=\mathcal V(I)\in\mathbb{R}^{N\times d_v}$, where $N=UV$ is the number of pre-merger visual tokens on a $U\times V$ grid. Each token carries its two-dimensional patch location on this grid~\citep{dosovitskiy2021vit}. The projector maps $F$ to visual embeddings $E=\phi(F)$ of width $d$ and may merge adjacent patches. The question embeddings are $T=\mathcal T(x)\in\mathbb{R}^{J\times d}$. The decoder generates an answer autoregressively from the combined visual and text sequence $\operatorname{Concat}(E,T)$.

RSPrune partitions the $N$ patches into $M$ non-overlapping groups $G_1,\ldots,G_M$ following the native merger layout. In Qwen3-VL~\citep{bai2025qwen3vl}, each group is a $2\times2$ cell, so $M=N/4$. For a scoring layer $1\leq\ell<L$, the output of block $\ell$ supplies features for semantic scoring and spatial similarity. Block $\ell+1$ processes the full sequence, and RSPrune reuses its attention projections to score group removals. We then retain the outputs of $K$ groups per view and pass the shortened sequence through blocks $\ell+2,\ldots,L$.

\subsection{Semantic Relevance}
\label{sec:relevance}

Let $f_i^\ell$ be the output feature of patch $i$ at block $\ell$. For each group $G_g$, we concatenate its patch features in native merger order to obtain $z_g$. The frozen merger $\phi$ projects this vector into the language embedding space, and we average the $J$ question embeddings $T_j$ in the same space:
\begin{equation}
u_g=\phi(z_g),\qquad t=\frac{1}{J}\sum_{j=1}^{J}T_j.
\end{equation}
We measure alignment with cosine similarity, then normalize the scores over all $M$ groups to obtain the semantic term used by SEC:
\begin{equation}
r_g=\cos(u_g,t),\qquad
p_g=\frac{\exp(r_g/\tau)}{\sum_{j=1}^{M}\exp(r_j/\tau)}.
\label{eq:relevance}
\end{equation}
Here $\tau>0$ is a temperature. We take the indices of the $K$ highest-scoring groups and use all of their patches as queries:
\begin{equation}
\mathcal P=\operatorname{TopK}(\mathbf r,K),
\qquad \mathcal Q=\bigcup_{g\in\mathcal P}G_g.
\end{equation}
For removal scoring, we normalize relevance within $\mathcal P$ and assign each patch $i\in G_g$ with $g\in\mathcal P$ an equal share of its group's mass:
\begin{equation}
\pi_g=\frac{\exp(r_g/\tau)}
{\sum_{j\in\mathcal P}\exp(r_j/\tau)},
\qquad w_i=\frac{\pi_g}{|G_g|}.
\label{eq:query_weight}
\end{equation}
These weights sum to one over $\mathcal Q$. Thus $p_g$ scores direct relevance in the retention objective, while $w_i$ weights the attention readouts used to measure removal sensitivity.

\subsection{Query-Conditioned Removal Sensitivity}
\label{sec:sensitivity}

We reuse the native query, key, and value projections of block $\ell+1$, including positional rotations on queries and keys. For each query patch $i\in\mathcal Q$ and head $h$, let $a_{ij}^{h}$ be its scaled dot-product attention weight on source patch $j$, normalized over the full visual sequence~\citep{vaswani2017attention}. The readout before the attention output projection is $o_i^h=\sum_j a_{ij}^{h}v_j^h$. A source's effect depends on its value as well as its attention weight~\citep{kobayashi2020attention}.

Because merger groups are disjoint, removing a source group $G_g$ with $g\notin\mathcal P$ leaves $\mathcal Q\setminus G_g=\mathcal Q$ and preserves the normalization of the query weights. We mask the keys and values of $G_g$ while holding the queries and the logits of the surviving sources fixed~\citep{goel2026caote}. Let $m_{ig}^h$ and $b_{ig}^h$ be the removed attention mass and weighted value sum:
\begin{equation}
m_{ig}^h=\sum_{j\in G_g} a_{ij}^{h},
\qquad
b_{ig}^h=\sum_{j\in G_g} a_{ij}^{h}v_j^h.
\end{equation}
Renormalizing the remaining attention gives a readout $o_i^{h,(-g)}=(o_i^h-b_{ig}^h)/(1-m_{ig}^h)$. Its difference from the dense readout is
\begin{equation}
\Delta_{ig}^h
= o_i^h-o_i^{h,(-g)}
= \frac{b_{ig}^h-m_{ig}^h o_i^h}{1-m_{ig}^h}.
\label{eq:perturbation}
\end{equation}
For SEC, we average squared readout changes over the $H_a$ heads and aggregate the query patches using $w_i$. We set the removal weight of each query group to zero:
\begin{equation}
R_g=
\begin{cases}
\displaystyle \frac{1}{H_a}\sum_{i\in\mathcal Q}\sum_h
w_i\|\Delta_{ig}^h\|_2^2, & g\notin\mathcal P,\\[2pt]
0, & g\in\mathcal P.
\end{cases}
\label{eq:sensitivity}
\end{equation}
The implementation applies the zero weights after aggregating the readout changes. It reuses attention weights across source groups in each query batch and evaluates a masked softmax directly when the removed mass approaches one. These readout changes score the subsequent gather, which takes place after the full forward pass of block $\ell+1$.

\subsection{Spatial Evidence Coverage}
\label{sec:selection}

Existing token selection methods explore query-weighted coverage
of projected tokens~\citep{zhu2026coverage} or feature-space
coverage~\citep{du2026coin}. In contrast, our Spatial Evidence
Coverage (SEC) jointly considers semantic relevance $p_g$ and
the removal sensitivity $R_j$ of visual groups, allowing any
group, including query groups, to be retained.

To preserve spatially complementary evidence, we define
$C_{gj}$ as the nonnegative cosine similarity between group
features $z_g$ and $z_j$. Following spatially constrained
token selection~\citep{li2023ailurus,zou2026condensevlm},
we set $C_{gj}=0$ outside a square neighborhood of radius $r$
and $C_{gg}=1$. This local constraint prevents spatially
distant but visually similar instances from being treated
as interchangeable, which is particularly important for
remote sensing counting~\citep{xu2026uavesprune}.

Starting from $S=\varnothing$, we maintain the maximum
coverage $c_j$ of each group $j$, initialized to zero.
At each iteration, the marginal coverage gain of an
unselected group $g$ is
\begin{equation}
H_g = \sum_j R_j [C_{gj}-c_j]_+,
\end{equation}
and the next group is selected by
\begin{equation}
g^\star = \arg\max_{g\notin S}
\left(p_g+\lambda H_g\right),
\label{eq:marginal_gain}
\end{equation}
where $[x]_+=\max(0,x)$ and $\lambda\geq0$ balances
semantic relevance and spatial coverage. After selection,
we update $c_j\leftarrow\max(c_j,C_{g^\star j})$ for
neighbors of $g^\star$.

This greedy strategy maximizes the marginal gain of the
monotone submodular objective
\begin{equation}
F(S)=\sum_{g\in S}p_g+
\lambda\sum_j R_j\max_{g\in S}C_{gj},
\end{equation}
achieving a $(1-1/e)$ approximation under the cardinality
constraint~\citep{nemhauser1978submodular}. If all remaining
groups have zero coverage gain, selection reduces to
semantic relevance ranking. When $K=M$, all groups are
retained and removal scoring is skipped. \textit{The complete selection procedure is provided in the appendi}x.

Finally, we retain all patches within the selected groups,
preserving their original order and positions. The native
merger produces $K$ visual tokens per view, with the same
indices applied to align auxiliary visual features and
image positions in Qwen3-VL.


\section{Experiments}

\subsection{Experimental Setup}

\begin{table*}[!t]
\centering
\caption{Performance comparison on XLRS-Bench~\citep{wang2025xlrs}, LRS-VQA~\citep{luo2025lrs},
and MME-RealWorld-RS~\citep{zhang2025mmerealworld}. The best and second-best results
are highlighted in blue and light blue, respectively.
Lower inference time and TFLOPs indicate better efficiency.}
\label{tab:three_dataset_results}

\setlength{\tabcolsep}{2.5pt}
\renewcommand{\arraystretch}{0.94}
\small

\resizebox{\textwidth}{!}{
\begin{tabular}{lcccccccccccccc}
\toprule
\multirow{2}{*}{\textbf{Method}}
& \multicolumn{3}{c}{\textbf{XLRS-Bench}}
& \multicolumn{4}{c}{\textbf{LRS-VQA}}
& \multicolumn{4}{c}{\textbf{MME-RS}}
& \textbf{3-Dataset}
& \multicolumn{2}{c}{\textbf{Efficiency}} \\

\cmidrule(lr){2-4}
\cmidrule(lr){5-8}
\cmidrule(lr){9-12}
\cmidrule(lr){13-13}
\cmidrule(lr){14-15}

& \textbf{Perception}
& \textbf{Reasoning}
& \textbf{Avg.}
& \textbf{FAIR}
& \textbf{Bridge}
& \textbf{STAR}
& \textbf{Avg.}
& \textbf{Position}
& \textbf{Color}
& \textbf{Count}
& \textbf{Avg.}
& \textbf{Avg.}
& \textbf{Time (s)}
& \textbf{TFLOPs} \\

\midrule

\multicolumn{15}{@{}l}{
\scriptsize\textcolor{GroupGray}{\textsc{Closed-source MLLMs}}
} \\[-2pt]

Claude 3.7 Sonnet~\citep{anthropic2025claude37}
& 36.0 & 47.6 & 40.5
& 25.7 & 29.5 & 30.1 & 28.4
& 56.6 & 52.1 & 28.5 & 45.7
& 38.2
& -- & -- \\

GPT-4o~\citep{openai2024gpt4o}
& 24.4 & 45.2 & 32.4
& 22.2 & 31.8 & 27.4 & 27.1
& 60.6 & 60.3 & \second{34.3} & 51.7
& 37.1
& -- & -- \\

Gemini 2.5 Pro~\citep{google2025gemini25pro}
& 41.9 & 47.5 & 44.1
& 28.9 & 31.2 & 32.7 & 30.9
& 28.9 & 31.2 & 32.7 & 30.9
& 35.3
& -- & -- \\

\midrule

\multicolumn{15}{@{}l}{
\scriptsize\textcolor{GroupGray}{\textsc{Open-weight MLLMs}}
} \\[-2pt]

LLaVA-OV-7B~\citep{li2025llavaov}
& 37.7 & 52.5 & 43.4
& 20.6 & \second{35.1} & 26.1 & 27.3
& 64.8 & \second{61.4} & 33.8 & 53.3
& 41.3
& 4.3 & 141.3 \\

InternVL3-8B~\citep{zhu2025internvl3}
& 40.8 & 53.3 & 45.6
& 24.8 & 33.4 & 29.3 & 29.2
& 24.8 & 33.4 & 29.3 & 29.2
& 34.7
& 1.7 & 53.4 \\

Qwen2.5-VL-7B~\citep{bai2025qwen25vl}
& 45.7 & 50.1 & 47.4
& 23.9 & 34.2 & 30.2 & 29.4
& 55.9 & 48.5 & 18.6 & 41.0
& 39.3
& 2.6 & 117.8 \\

Qwen3-VL-8B~\citep{bai2025qwen3vl}
& \second{45.9} & 57.6 & 50.4
& \best{29.7} & 32.8 & \best{35.0} & \second{32.5}
& 48.1 & 56.4 & 21.4 & 41.9
& 41.6
& 3.2 & 102.3 \\

\midrule

\multicolumn{15}{@{}l}{
\scriptsize\textcolor{GroupGray}{\textsc{Remote Sensing Foundation Models}}
} \\[-2pt]

GeoChat~\citep{kuckreja2024geochat}
& 21.0 & 26.2 & 22.9
& 20.2 & 24.5 & 13.8 & 19.5
& 25.1 & 23.1 & 15.7 & 21.3
& 21.2
& 1.4 & 20.7 \\

EarthDial~\citep{soni2025earthdial}
& 31.2 & 54.9 & 40.3
& 15.3 & 25.8 & 19.6 & 19.2
& 42.6 & 26.5 & 25.9 & 31.7
& 30.4
& \second{1.4} & \second{10.8} \\

VHM~\citep{pang2025vhm}
& 27.0 & 42.1 & 32.8
& 24.3 & 27.5 & 28.3 & 26.7
& 35.2 & 20.3 & 16.8 & 24.1
& 27.9
& 2.3 & \best{9.8} \\

\midrule

\multicolumn{15}{@{}l}{
\scriptsize\textcolor{GroupGray}{\textsc{Visual Token Pruning for UHR Remote Sensing VQA}}
} \\[-2pt]

GeoLLaVA-8K~\citep{wang2025geollava}
& 44.5 & \best{62.6} & \best{51.5}
& 21.8 & 29.2 & 26.4 & 25.8
& 34.9 & 27.9 & 22.3 & 28.4
& 35.2
& 1.6 & 54.4 \\

UHR-BAT~\citep{dang2026uhrbat}
& 43.4 & 56.9 & 48.6
& 16.6 & 23.5 & 20.0 & 20.0
& 44.0 & 42.0 & 14.0 & 33.3
& 34.0
& 419.7 & 863.2 \\

\multicolumn{15}{@{}l}{
\scriptsize\textcolor{GroupGray}{\textsc{Visual Search and Tool-based Exploration for UHR Remote Sensing VQA}}
} \\[-2pt]
ZoomSearch~\citep{zhou2025zoomsearch}
& 44.8 & 53.1 & 48.0
& 25.9 & 31.2 & 33.5 & 30.2
& \second{67.1} & 46.8 & \best{52.0} & \second{54.4}
& \second{44.2}
& 15.3 & 1033.1 \\

ZoomEarth~\citep{liu2026zoomearth}
& 33.6 & 48.3 & 39.2
& 20.0 & 23.2 & 21.6 & 21.6
& 46.6 & 41.9 & 27.6 & 38.7
& 33.2
& 22.3 & 17.1 \\

\midrule

\textbf{RSPrune}
& \best{46.0} & \second{58.5} & \second{50.8}
& \second{29.1} & \best{37.9} & \second{34.0} & \best{33.7}
& \best{75.7} & \best{66.1} & 29.1 & \best{56.9}
& \best{47.1}
& \best{0.5} & 45.2 \\

\bottomrule
\end{tabular}
}
\end{table*}

\paragraph{Datasets.}
We evaluate RSPrune on three benchmarks in a zero-shot setting.
\textbf{XLRS-Bench}~\citep{wang2025xlrs} covers 16 subtasks on UHR images
averaging approximately $8{,}500 \times 8{,}500$ pixels. We evaluate its 13 VQA tasks.
\textbf{LRS-VQA}~\citep{luo2025lrs} contains 1,657 images with resolutions
ranging from 1,024 to 27,328 pixels and 7,333 open-ended QA pairs across eight categories.
\textbf{MME-RealWorld-RS}~\citep{zhang2025mmerealworld} is the remote sensing
subset of MME-RealWorld. Its 1,298 images range in resolution from 689 to
11,500 pixels, and its 3,738 single-choice questions cover color, count, and position.

\paragraph{Comparison methods.}
We compare RSPrune with general-purpose MLLMs and remote sensing foundation models,
including GeoChat~\citep{kuckreja2024geochat},
EarthDial~\citep{soni2025earthdial}, and VHM~\citep{pang2025vhm}.
For UHR remote sensing VQA, ZoomSearch~\citep{zhou2025zoomsearch} uses visual
search, ZoomEarth~\citep{liu2026zoomearth} uses tool-based exploration, and
GeoLLaVA-8K~\citep{wang2025geollava} and UHR-BAT~\citep{dang2026uhrbat} use
visual token pruning.
We further compare RSPrune with three training-free token pruning methods for
general VQA at matched pruning ratios, namely VisionZip~\citep{yang2025visionzip},
ZOO-Prune~\citep{kim2026zoo}, and DivPrune~\citep{alvar2025divprune}.

\paragraph{Implementation Details.}
We implement RSPrune in PyTorch 2.14.1 with
BF16 inference on NVIDIA H200 NVL GPUs. Unless otherwise
specified, we use Qwen3-VL-8B-Instruct~\citep{bai2025qwen3vl} as the backbone,
scoring at ViT block $\ell=17$ and pruning 80\% of visual
tokens after block 18.
We resize input images to at most $2048^2$ pixels while preserving their aspect ratios.

\paragraph{Evaluation metrics.}
Avg.\ denotes the unweighted mean accuracy across the
13 XLRS-Bench subtasks, three LRS-VQA subsets, or three
MME-RS categories. The overall average equally weights
the three benchmarks. We report mean per-sample latency
from visual encoding to answer decoding, excluding
preprocessing, and estimated FLOPs (TFLOPs), including
visual encoding, token selection, and language-model
inference. Each multiply--accumulate counts as two FLOPs.

\subsection{Comparison with SOTA methods}

\begin{table*}[!t]
\centering
\caption{Comparison of RSPrune with training-free token pruning methods for
general VQA on XLRS-Bench~\citep{wang2025xlrs},
MME-RS~\citep{zhang2025mmerealworld}, and LRS-VQA~\citep{luo2025lrs} using Qwen3-VL-8B~\citep{bai2025qwen3vl}. Changes are relative to the unpruned baseline and use the displayed scores for color and count.}
\label{tab:three_benchmark_pruning}

\scriptsize
\setlength{\tabcolsep}{4.6pt}
\renewcommand{\arraystretch}{0.90}

\resizebox{\textwidth}{!}{
\begin{tabular}{
l ccc @{\hspace{7pt}}
  cccc @{\hspace{7pt}}
  cccc @{\hspace{7pt}}
  cc
}
\toprule

\multirow{2}{*}{\textbf{Method}}
& \multicolumn{3}{c}{\textbf{XLRS-Bench}}
& \multicolumn{4}{c}{\textbf{MME-RS}}
& \multicolumn{4}{c}{\textbf{LRS-VQA}}
& \multicolumn{2}{c}{\textbf{Efficiency}} \\

\cmidrule(lr){2-4}
\cmidrule(lr){5-8}
\cmidrule(lr){9-12}
\cmidrule(lr){13-14}

& \textbf{Per.}
& \textbf{Reas.}
& \textbf{Avg.}
& \textbf{Position}
& \textbf{Color}
& \textbf{Count}
& \textbf{Avg.}
& \textbf{FAIR}
& \textbf{Bridge}
& \textbf{STAR}
& \textbf{Avg.}
& \textbf{Time}
& \textbf{TFLOPs} \\

\midrule

Qwen3-VL-8B~\citep{bai2025qwen3vl}
& 45.9 & 57.6 & 50.4
& 48.1 & 56.4 & 21.4 & 41.9
& 29.7 & 32.8 & 35.0 & 32.5
& 3.2 & 102.3 \\

\midrule
\rowcolor{gray!10}
\multicolumn{14}{c}{\textbf{Pruning Ratio: 70.0\%}} \\

\multirow{2}{*}{VisionZip~\citep{yang2025visionzip}}
& \second{45.0} & 57.5 & \second{49.8}
& 73.0 & 60.3 & \second{26.1} & 53.2
& \best{29.9} & \second{32.7} & \best{33.9} & \second{32.1}
& \second{2.1} & \second{64.1} \\

&
\downchg{1.9} & \downchg{0.2} & \downchg{1.1}
& \upchg{51.9} & \upchg{6.9} & \upchg{22.0} & \upchg{26.7}
& \bestup{0.6} & \downchg{0.4} & \bestdown{3.3} & \downchg{1.1}
& \downchg{33.6} & \downchg{37.3} \\

\addlinespace[1pt]

\multirow{2}{*}{ZOO-Prune~\citep{kim2026zoo}}
& 43.7 & \second{57.5} & 49.0
& 73.0 & \second{62.7} & 25.4 & \second{53.7}
& 28.9 & 32.5 & \second{33.5} & 31.6
& 6.8 & 93.7 \\

&
\downchg{4.7} & \downchg{0.1} & \downchg{2.7}
& \upchg{51.9} & \upchg{11.2} & \upchg{18.7} & \upchg{28.0}
& \downchg{2.6} & \downchg{0.9} & \downchg{4.4} & \downchg{2.7}
& \upchg{116.7} & \downchg{8.4} \\

\addlinespace[1pt]

\multirow{2}{*}{DivPrune~\citep{alvar2025divprune}}
& 44.2 & 56.2 & 48.8
& \second{74.1} & 57.8 & 20.8 & 50.9
& 28.9 & 32.4 & 32.8 & 31.4
& 6.6 & 64.2 \\

&
\downchg{3.7} & \downchg{2.4} & \downchg{3.1}
& \upchg{54.2} & \upchg{2.5} & \downchg{2.8} & \upchg{21.4}
& \downchg{2.6} & \downchg{1.2} & \downchg{6.4} & \downchg{3.5}
& \upchg{108.7} & \downchg{37.2} \\

\addlinespace[1pt]

\multirow{2}{*}{\textbf{RSPrune}}
& \best{45.3} & \best{58.5} & \best{50.4}
& \best{75.7} & \best{66.1} & \best{29.1} & \best{56.9}
& \second{29.5} & \best{35.6} & 33.3 & \best{32.8}
& \best{0.6} & \best{51.5} \\

&
\bestdown{1.3} & \bestup{1.5} & \bestdown{0.0}
& \bestup{57.4} & \bestup{17.2} & \bestup{36.0} & \bestup{35.8}
& \downchg{0.8} & \bestup{8.5} & \downchg{4.8} & \bestup{0.9}
& \bestdown{82.3} & \bestdown{49.6} \\

\midrule
\rowcolor{gray!10}
\multicolumn{14}{c}{\textbf{Pruning Ratio: 80.0\%}} \\

\multirow{2}{*}{VisionZip~\citep{yang2025visionzip}}
& \best{46.2} & \second{57.1} & \second{50.4}
& 70.2 & 58.1 & \second{25.0} & 51.1
& \best{29.9} & \second{32.7} & \second{33.9} & \second{32.1}
& \second{2.0} & \second{59.0} \\

&
\bestup{0.7} & \downchg{0.8} & \upchg{0.1}
& \upchg{46.0} & \upchg{3.0} & \upchg{16.8} & \upchg{21.8}
& \upchg{0.6} & \downchg{0.4} & \downchg{3.3} & \downchg{1.1}
& \downchg{35.8} & \downchg{42.3} \\

\addlinespace[1pt]

\multirow{2}{*}{ZOO-Prune~\citep{kim2026zoo}}
& 44.7 & 56.6 & 49.3
& \second{71.6} & \second{62.0} & 24.5 & \second{52.7}
& 28.9 & 32.5 & 33.5 & 31.6
& 4.8 & 100.3 \\

&
\downchg{2.6} & \downchg{1.7} & \downchg{2.2}
& \upchg{48.9} & \upchg{9.9} & \upchg{14.5} & \upchg{25.6}
& \downchg{2.6} & \downchg{0.9} & \downchg{4.4} & \downchg{2.7}
& \upchg{53.0} & \downchg{2.0} \\

\addlinespace[1pt]

\multirow{2}{*}{DivPrune~\citep{alvar2025divprune}}
& 45.2 & 55.8 & 49.3
& \second{71.6} & 56.2 & 17.8 & 48.5
& 28.9 & 32.4 & 32.8 & 31.4
& 4.6 & 59.1 \\

&
\downchg{1.5} & \downchg{3.1} & \downchg{2.2}
& \upchg{48.9} & \downchg{0.4} & \downchg{16.8} & \upchg{15.7}
& \downchg{2.6} & \downchg{1.2} & \downchg{6.4} & \downchg{3.5}
& \upchg{44.5} & \downchg{42.2} \\

\addlinespace[1pt]

\multirow{2}{*}{\textbf{RSPrune}}
& \second{46.0} & \best{58.5} & \best{50.8}
& \best{75.3} & \best{65.2} & \best{28.1} & \best{56.2}
& \second{29.1} & \best{37.9} & \best{34.0} & \best{33.7}
& \best{0.5} & \best{45.2} \\

&
\upchg{0.3} & \bestup{1.5} & \bestup{0.8}
& \bestup{56.7} & \bestup{15.6} & \bestup{31.3} & \bestup{34.0}
& \downchg{1.9} & \bestup{15.6} & \bestdown{2.7} & \bestup{3.7}
& \bestdown{84.5} & \bestdown{55.8} \\

\midrule
\rowcolor{gray!10}
\multicolumn{14}{c}{\textbf{Pruning Ratio: 90.0\%}} \\

\multirow{2}{*}{VisionZip~\citep{yang2025visionzip}}
& \best{45.0} & 56.9 & \second{49.6}
& 64.6 & 54.4 & 23.3 & 47.5
& \best{29.0} & \second{31.5} & \best{33.3} & \best{31.3}
& \second{2.0} & \second{54.0} \\

&
\bestdown{1.8} & \downchg{1.2} & \downchg{1.5}
& \upchg{34.4} & \downchg{3.5} & \upchg{8.9} & \upchg{13.1}
& \bestdown{2.5} & \downchg{3.8} & \bestdown{5.0} & \bestdown{3.8}
& \downchg{36.3} & \downchg{47.2} \\

\addlinespace[1pt]

\multirow{2}{*}{ZOO-Prune~\citep{kim2026zoo}}
& \second{44.7} & \second{57.3} & 49.6
& 67.4 & \second{59.9} & \second{23.4} & \second{50.2}
& 27.7 & \second{31.5} & 31.9 & 30.4
& 3.3 & 95.2 \\

&
\downchg{2.5} & \downchg{0.6} & \downchg{1.6}
& \upchg{40.2} & \upchg{6.2} & \upchg{9.3} & \upchg{19.8}
& \downchg{6.8} & \downchg{3.8} & \downchg{8.8} & \downchg{6.5}
& \upchg{5.0} & \downchg{6.9} \\

\addlinespace[1pt]

\multirow{2}{*}{DivPrune~\citep{alvar2025divprune}}
& 43.5 & 57.2 & 48.8
& \second{71.6} & 56.2 & 17.8 & 48.5
& \second{27.9} & 30.9 & 32.0 & 30.2
& 2.9 & 54.1 \\

&
\downchg{5.1} & \downchg{0.7} & \downchg{3.2}
& \upchg{48.9} & \downchg{0.4} & \downchg{16.8} & \upchg{15.7}
& \downchg{6.2} & \downchg{5.8} & \downchg{8.6} & \downchg{7.0}
& \downchg{7.3} & \downchg{47.1} \\

\addlinespace[1pt]

\multirow{2}{*}{\textbf{RSPrune}}
& 44.4 & \best{58.5} & \best{49.8}
& \best{73.1} & \best{64.5} & \best{27.5} & \best{55.1}
& 26.8 & \best{32.2} & \second{32.5} & \second{30.5}
& \best{0.4} & \best{39.1} \\

&
\downchg{3.3} & \bestup{1.5} & \bestdown{1.2}
& \bestup{52.1} & \bestup{14.4} & \bestup{28.5}& \bestup{31.3}
& \downchg{9.8} & \bestdown{1.8} & \downchg{7.1} & \downchg{6.1}
& \bestdown{87.9} & \bestdown{61.7} \\

\bottomrule
\end{tabular}
}

\end{table*}

\paragraph{Quantitative Results}
As shown in \cref{tab:three_dataset_results}, RSPrune achieves state-of-the-art
accuracy on LRS-VQA and MME-RealWorld-RS and the highest three-benchmark
average at 47.1\%. At 70\% pruning on MME-RealWorld-RS, it leads by 8.6
percentage points on position and 4.7 on color. These gains suggest that
RSPrune retains the landmarks needed to locate the queried object and the
patches that reveal its color, while pruning unrelated regions that could
divert attention. RSPrune also leads on LRS-VQA's Bridge subset and on
XLRS-Bench perception.
Counting also improves from 21.4\% to 29.1\%.

\paragraph{Token Pruning on a Shared Backbone}
\Cref{tab:three_benchmark_pruning} compares RSPrune with three post-encoder
methods on Qwen3-VL-8B. VisionZip uses attention and similarity, DivPrune uses
diversity, and ZOO-Prune combines diversity with projector sensitivity.
RSPrune shortens the input to later encoder blocks, yielding the lowest latency
and FLOPs at every tested ratio. At 80\% pruning, it cuts latency by 84.5\%
and FLOPs by 55.8\% while improving accuracy over the unpruned backbone on all
three benchmarks. It leads the pruning baselines on XLRS-Bench and
MME-RealWorld-RS at every ratio and on LRS-VQA at 70\% and 80\%. These gains
suggest that removal sensitivity and spatial coverage help retain complementary
regions that support question-relevant features.

\begin{figure}[!t]
    \centering
    \includegraphics[width=\linewidth]{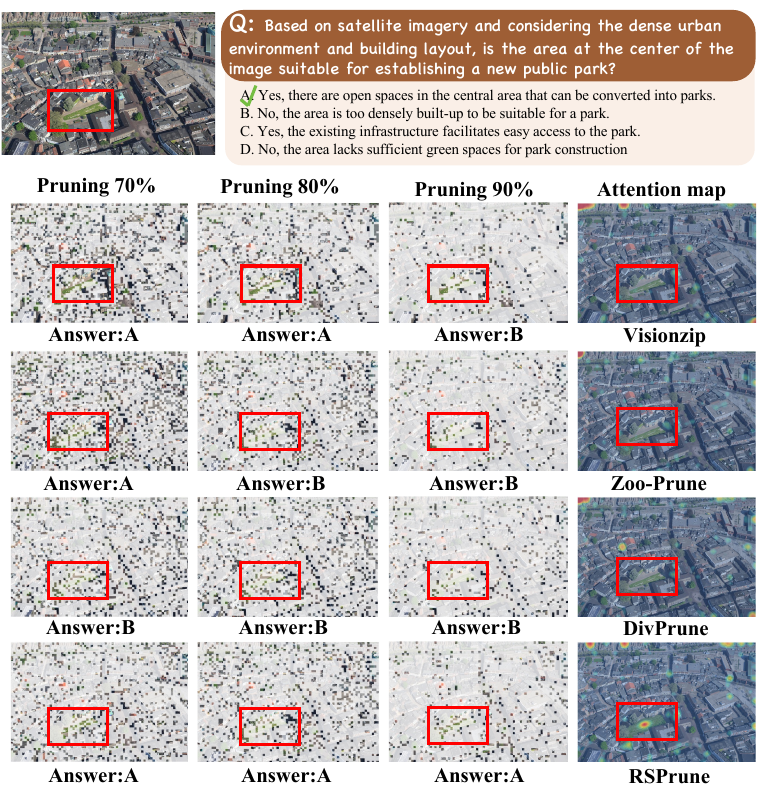}
    \caption{
    Qualitative comparison on an urban planning question.
    The first three columns show retained visual tokens and predicted answers at 70\%, 80\%, and 90\% pruning. The last column shows 90\% pruning attention maps.
    }
    \label{fig:comp}
\end{figure}

\paragraph{Qualitative comparison.}
In \cref{fig:comp}, a central open space makes a park feasible. VisionZip
misclassifies the site as too densely built up at 90\% pruning, ZOO-Prune
from 80\%, and DivPrune at all three ratios. The rightmost column visualizes
attention at 90\% pruning. Each baseline retains patches inside the box, yet
its strongest responses lie elsewhere. Dominance, diversity, and projector
sensitivity can thus preserve features of the surrounding city while missing
the opening's significance for this question. RSPrune scores groups by their
influence on question-relevant features. Its attention shows a distinct peak
inside the opening, and it answers correctly at all three ratios.

\subsection{Ablation Study}

\begin{figure}[!t]
    \centering
    \includegraphics[width=\linewidth]{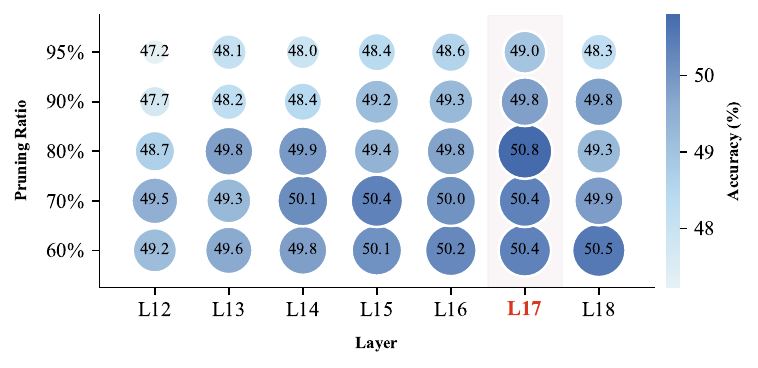}
    \caption{
    VQA accuracy (\%) across ViT layers 12--18 and visual token pruning ratios of 60--95\%.
    }
    \label{fig:intro_layer_acc}
\end{figure}

\paragraph{Pruning depth.}
At 80\% pruning, accuracy rises from 48.7\% at layer 12 to 50.8\% at layer 17, then drops to 49.3\% at layer 18 (\cref{fig:intro_layer_acc}). Earlier pruning shortens more of the encoder, but it also commits to a token set before later blocks refine its features. Layer 17 achieves the best score at 80\% and 95\% pruning, while layer 18 leads at 60\%, so the depth and pruning ratio should be considered together.

\begin{table}[!t]
\centering
\caption{Accuracy (\%) for scoring and selection variants under different pruning ratios.}
\label{tab:ablation_transposed}

\scriptsize
\setlength{\tabcolsep}{2.8pt}
\renewcommand{\arraystretch}{1.08}

\resizebox{\columnwidth}{!}{
\begin{tabular}{l|ccccc}
\toprule
\textbf{Metric}
& \textbf{Text-Cos}
& \textbf{Attention}
& \textbf{Remov.}
& \textbf{Remov.(+SEC)}
& \textbf{RSPrune} \\
\midrule
\rowcolor{gray!10}
\multicolumn{6}{c}{\textbf{Pruning Ratio: 70.0\%}} \\

\textbf{Perception}
& 43.7 & \second{44.9} & \best{45.3} & 44.8 & \best{45.3} \\

\textbf{Reasoning}
& \best{58.5} & 57.9 & \second{58.1} & 57.5 & \best{58.5} \\

\textbf{Avg.}
& 49.4 & 50.0 & \second{50.2} & 49.7 & \best{50.4} \\

\midrule
\rowcolor{gray!10}
\multicolumn{6}{c}{\textbf{Pruning Ratio: 80.0\%}} \\

\textbf{Perception}
& 42.3 & 45.4 & 45.3 & \second{45.5} & \best{46.0} \\

\textbf{Reasoning}
& 58.6 & 57.5 & \best{59.1} & \second{58.7} & 58.5 \\

\textbf{Avg.}
& 48.5 & 50.0 & \second{50.6} & \second{50.6} & \best{50.8} \\

\midrule
\rowcolor{gray!10}
\multicolumn{6}{c}{\textbf{Pruning Ratio: 90.0\%}} \\

\textbf{Perception}
& 41.1 & 43.9 & 43.8 & \best{44.5} & \second{44.4} \\

\textbf{Reasoning}
& 56.7 & 56.2 & \second{57.1} & 56.9 & \best{58.5} \\

\textbf{Avg.}
& 47.1 & 48.6 & 49.0 & \second{49.3} & \best{49.8} \\

\bottomrule
\end{tabular}
}
\end{table}

\paragraph{Scoring and Selection.}
Text-Cos scores direct alignment with the question.
Removal sensitivity measures how much a group's removal changes
question-relevant attention readouts while holding the queries fixed.
In \cref{eq:perturbation}, this change depends on the group's attention
mass and the difference between its attention-weighted mean value and
the full readout. Even a highly attended group has little effect if its
mean value resembles the full readout. This helps explain why
removal-based scoring outperforms Text-Cos and attention scoring in
average accuracy at all three pruning ratios (\cref{tab:ablation_transposed}). SEC reduces local redundancy by giving less credit for covering sources
already represented by a selected neighbor. Direct semantic relevance
keeps question-aligned groups competitive, including query groups with
zero removal weight. At 90\% pruning, adding SEC raises perception
accuracy from 43.8\% to 44.5\%. Adding semantic relevance in the full
RSPrune raises reasoning accuracy from 56.9\% to 58.5\%, with perception
at 44.4\%. 

\begin{table}[t]
\centering
\caption{Performance comparison under different pruning ratios
for three backbones. Relative changes are calculated against
the corresponding unpruned baseline. Red indicates favorable
changes in accuracy or computational efficiency.}
\label{tab:backbone_pruning_ablation}

\scriptsize
\setlength{\tabcolsep}{1.6pt}
\renewcommand{\arraystretch}{1.12}

\begin{tabular}{l|ccc|cc}
\toprule
\textbf{Prune}
& \textbf{Perception}
& \textbf{Reasoning}
& \textbf{Avg.}
& \textbf{Time (s)}
& \textbf{TFLOPs} \\
\midrule

\rowcolor{gray!10}
\multicolumn{6}{c}{\textbf{Qwen3-VL-8B}~\citep{bai2025qwen3vl}} \\

Base
& 45.9\,\base{100.0}
& 57.6\,\base{100.0}
& 50.4\,\base{100.0}
& 3.2\,\base{100.0}
& 102.3\,\base{100.0} \\

70.0\%
& 45.3\,\chgdown{1.3}
& 58.5\,\gainup{1.5}
& 50.4\,\chgdown{0.0}
& 0.6\,\gaindown{82.2}
& 51.5\,\gaindown{49.7} \\

80.0\%
& 46.0\,\gainup{0.3}
& 58.5\,\gainup{1.5}
& 50.8\,\gainup{0.8}
& 0.5\,\gaindown{84.4}
& 45.2\,\gaindown{55.8} \\

90.0\%
& 44.4\,\chgdown{3.3}
& 58.5\,\gainup{1.5}
& 49.8\,\chgdown{1.2}
& 0.4\,\gaindown{87.9}
& 39.1\,\gaindown{61.8} \\

\midrule

\rowcolor{gray!10}
\multicolumn{6}{c}{\textbf{LLaVA-OV-7B}~\citep{li2025llavaov}} \\

Base
& 37.7\,\base{100.0}
& 52.5\,\base{100.0}
& 43.4\,\base{100.0}
& 4.3\,\base{100.0}
& 141.3\,\base{100.0} \\

70.0\%
& 36.2\,\chgdown{4.1}
& 55.2\,\gainup{5.1}
& 43.5\,\gainup{0.2}
& 1.8\,\gaindown{57.5}
& 70.3\,\gaindown{50.2} \\

80.0\%
& 36.5\,\chgdown{3.2}
& 54.7\,\gainup{4.1}
& 43.5\,\gainup{0.2}
& 1.8\,\gaindown{59.4}
& 65.2\,\gaindown{53.9} \\

90.0\%
& 37.1\,\chgdown{1.7}
& 55.1\,\gainup{5.0}
& 44.0\,\gainup{1.4}
& 1.5\,\gaindown{65.1}
& 63.0\,\gaindown{55.4} \\

\midrule

\rowcolor{gray!10}
\multicolumn{6}{c}{\textbf{InternVL3-8B}~\citep{zhu2025internvl3}} \\

Base
& 40.8\,\base{100.0}
& 53.3\,\base{100.0}
& 45.6\,\base{100.0}
& 1.7\,\base{100.0}
& 53.4\,\base{100.0} \\

70.0\%
& 39.2\,\chgdown{4.0}
& 55.3\,\gainup{3.8}
& 45.4\,\chgdown{0.5}
& 1.2\,\gaindown{32.0}
& 17.6\,\gaindown{67.1} \\

80.0\%
& 38.7\,\chgdown{5.2}
& 54.7\,\gainup{2.7}
& 44.9\,\chgdown{1.6}
& 1.0\,\gaindown{38.5}
& 14.1\,\gaindown{73.7} \\

90.0\%
& 36.2\,\chgdown{11.4}
& 55.3\,\gainup{3.8}
& 43.5\,\chgdown{4.5}
& 0.9\,\gaindown{46.2}
& 10.7\,\gaindown{80.0} \\

\bottomrule
\end{tabular}

\end{table}

\paragraph{Transfer across backbones.}
\Cref{tab:backbone_pruning_ablation} shows that the accuracy cost of pruning depends on the backbone. At 90\%, LLaVA-OneVision-7B~\citep{li2025llavaov} improves from 43.4\% to 44.0\%, while InternVL3-8B~\citep{zhu2025internvl3} drops from 45.6\% to 43.5\%. Reasoning improves on both backbones, but the perception drop is larger on InternVL3. Thus, the compute savings transfer to both backbones, while the choice of pruning ratio depends on how well each backbone preserves fine-grained evidence.

\begin{figure}[!t]
    \centering
    \includegraphics[width=\linewidth]{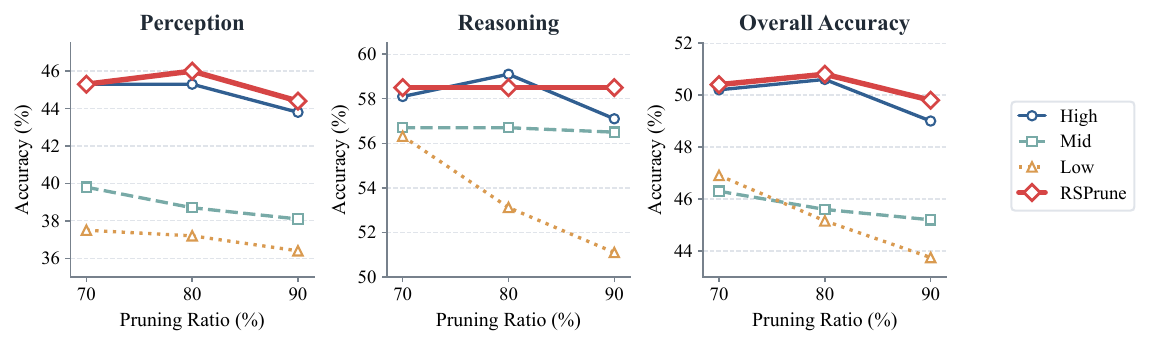}
 \caption{Effect of removal sensitivity on VQA performance under different
pruning ratios. High, Mid, and Low denote groups with different
removal sensitivity levels.
}

    \label{fig:riseprune_ablation_trends}
\end{figure}

\paragraph{Removal Sensitivity Analysis.}
High-sensitivity groups consistently yield better performance
than Mid- and Low-sensitivity groups, particularly under
aggressive pruning (\cref{fig:riseprune_ablation_trends}).
At 90\% pruning, their accuracies are 49.0\%, 45.2\%,
and 43.7\%, respectively, while RSPrune achieves the
highest overall accuracy across all pruning ratios.

\section{Conclusion}

We present RSPrune, a training-free method for intermediate-layer token pruning in UHR remote sensing MLLMs. It combines query-conditioned removal sensitivity and spatial evidence coverage to select visually relevant, computationally influential groups. Experiments on three benchmarks and three MLLM backbones demonstrate its effectiveness and transferability. At 80\% token reduction on XLRS-Bench, RSPrune slightly improves baseline accuracy (50.79\% vs. 50.38\%), while reducing latency by 84.5\% and FLOPs by 55.8\%. Counting remains challenging when nearby objects look alike. Future work could test whether incorporating instance boundaries into the coverage objective improves counting at a fixed token budget.

\clearpage
\renewcommand{\thepage}{S\arabic{page}}
\setcounter{page}{1}
\maketitlesupplementary
\appendix
\renewcommand{\thesection}{\arabic{section}}
\renewcommand{\thesubsection}{\thesection.\arabic{subsection}}
\renewcommand{\theHsection}{supp.\arabic{section}}
\renewcommand{\theHsubsection}{\theHsection.\arabic{subsection}}
\crefalias{section}{section}
\setcounter{figure}{0}
\setcounter{table}{0}
\setcounter{equation}{0}
\setcounter{algorithm}{0}
\renewcommand{\thefigure}{S\arabic{figure}}
\renewcommand{\thetable}{S\arabic{table}}
\renewcommand{\theequation}{S\arabic{equation}}
\renewcommand{\thealgorithm}{S\arabic{algorithm}}
\renewcommand{\theHfigure}{supp.\arabic{figure}}
\renewcommand{\theHtable}{supp.\arabic{table}}
\renewcommand{\theHequation}{supp.\arabic{equation}}
\providecommand{\theHalgorithm}{}
\renewcommand{\theHalgorithm}{supp.\arabic{algorithm}}

\section{Qualitative Token-Removal Analysis}
\label{supp:qualitative}
\label{supp:discussion}

\begin{figure*}[t]
    \centering
    \includegraphics[width=0.78\textwidth,height=0.77\textheight,keepaspectratio]{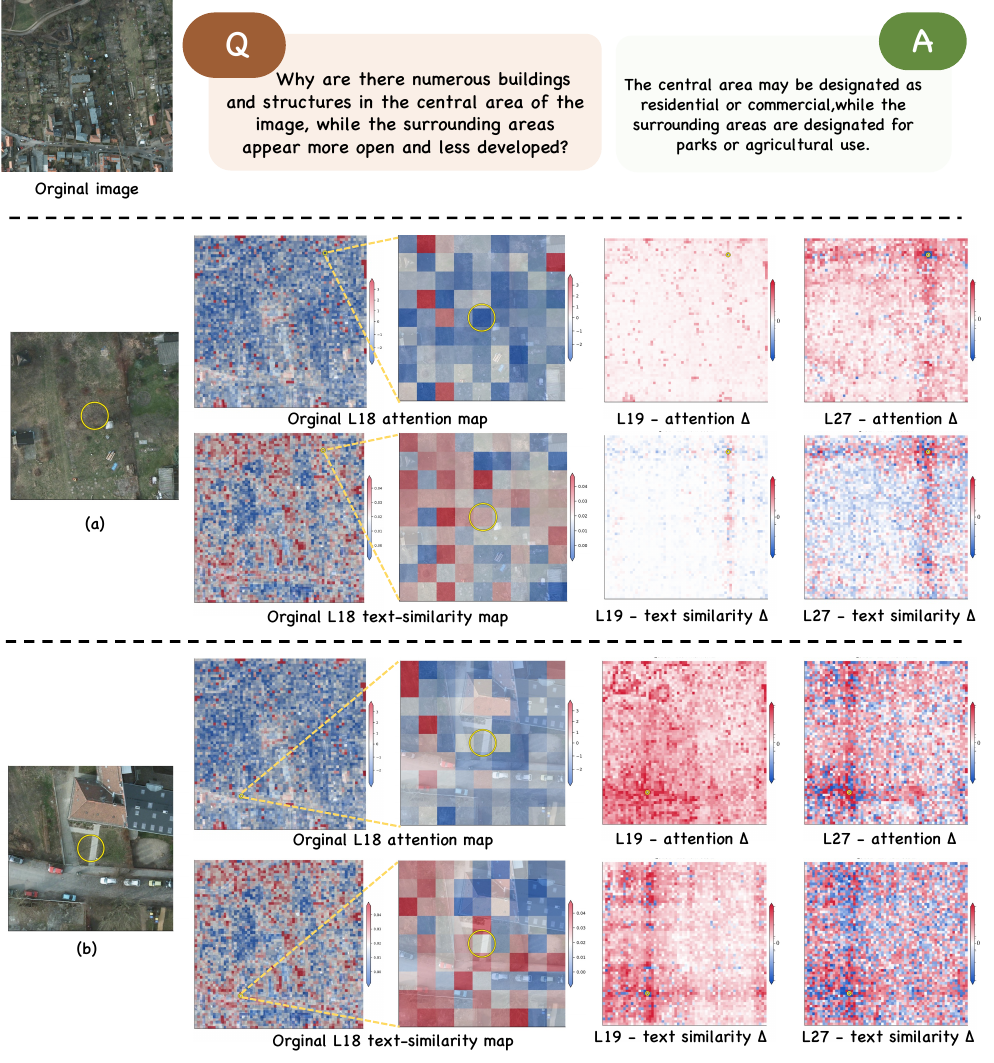}
    \caption{Propagation of individual group-removal effects. Each panel marks the selected group in the input image and shows the block-18 attention and text--vision similarity maps with enlarged views of that group. The two rightmost columns show changes at blocks 19 and 27. Panel (a) illustrates weak removal sensitivity with a sparse immediate response. Panel (b) illustrates stronger removal sensitivity with structured changes already at block 19 and widespread reorganization by block 27. Yellow circles mark the intervened groups.}
    \label{fig:supp_removal}
\end{figure*}

\Cref{fig:supp_removal} follows the two group removals from the pilot study in \cref{fig:shiyan} through the vision encoder. The question requires explaining the contrast between the densely built central area and the more open surroundings. Resolving this relation draws on evidence distributed across the scene. The original maps are measured at block 18, and the difference maps show the subsequent response at block 19 and the final visual block 27. Yellow circles mark the selected spatial groups, each corresponding to a complete merger unit. We examine the spatial distribution of each response across the two depths.

Query-conditioned removal sensitivity uses the native Q/K/V of block $\ell+1$ to evaluate a fixed-query counterfactual: how would its readouts change if a non-query source group were unavailable? The readout change in \cref{eq:perturbation} is exact when the keys and values of that group are masked and the queries remain fixed. In the actual forward pass, block $\ell+1$ processes the full sequence before gathering, so the surviving features retain the information mixed into them by that block. The shortened sequence first changes subsequent token interactions in block $\ell+2$. With the main-paper setting $\ell=17$, these operations use block-18 Q/K/V, gather after block 18, and first alter subsequent interactions in block 19. The score estimates source influence under the current attention geometry, while later blocks recompute Q/K/V from updated features.

\paragraph{High text--vision similarity and low removal sensitivity.}
A group can align with the question while contributing information already supplied by other groups. The low-sensitivity example in \cref{fig:supp_removal}(a) illustrates the resulting weak response. At block 19, the attention and text-similarity difference maps are largely pale, with sparse changes and a small response near the intervention. Thus, the next block's spatial organization is broadly preserved. By block 27, changes are more spatially dispersed, although the prominent response remains near the selected location. This evolution is consistent with a limited initial perturbation being redistributed through subsequent feature interactions.

\paragraph{Low text--vision similarity and high removal sensitivity.}
A weakly aligned group can supply contextual information used to update question-relevant features. In \cref{fig:supp_removal}(b), removing the high-sensitivity group produces a structured response across a much larger region already at block 19. The changes are concentrated around the lower and central parts of the scene and extend along spatial structures beyond the selected cell. Both attention and text similarity respond, indicating that the intervention affects feature mixing and question alignment together. At block 27, the differences become densely distributed throughout the scene. Their broader support is consistent with the initial disturbance propagating through later visual interactions.

\paragraph{Why the scores can disagree.}
The main-paper removal identity provides a direct explanation. For positive removed attention mass $m_{ig}^h$, define the removed group's attention-weighted mean Value as $\bar v_{ig}^h=b_{ig}^h/m_{ig}^h$. Then
\begin{equation}
\Delta_{ig}^h
=\frac{m_{ig}^h}{1-m_{ig}^h}
\left(\bar v_{ig}^h-o_i^h\right).
\label{supp:eq:value_residual}
\end{equation}
The effect depends jointly on attention mass and the difference between the removed Value contribution and the full readout. When $\bar v_{ig}^h$ is close to $o_i^h$, even a highly attended group can induce a small change. A group with lower attention can produce a larger change when its Value contribution is sufficiently different. Text--vision similarity measures direct alignment in the projected embedding space, adding another source of disagreement with this query-conditioned readout criterion~\citep{kobayashi2020attention,goel2026caote}.

\paragraph{From local disturbance to global reorganization.}
Block 19 exposes the immediate spatial response, while block 27 shows its accumulated propagation through later feature interactions. In \cref{fig:supp_removal}(a), the final maps retain a conspicuous focus near the intervened location despite more dispersed changes. In panel (b), dense differences span the scene in both attention and text alignment. The contrast at block 27 supports the view that groups with different removal sensitivities can have different downstream roles: a relatively localized contribution versus broader contextual influence. Such influence matters when answering requires relating central development to surrounding land use. These maps qualitatively illustrate changes in attention and text alignment across visual depths, motivating the combination of removal sensitivity, local feature coverage, and direct relevance discussed in \cref{supp:coverage_comparison}.

\section{Supplementary Details of SEC}
\label{supp:method}

\subsection{Detailed SEC Procedure}
\label{supp:procedure}

\paragraph{Preparing the selection inputs.}
For each image view, we form $M$ groups in native merger order. We retain $K$ groups and use the $K_q$ most relevant groups to form the index set $\mathcal P$, with $K_q=K$ by default. Their patches form the query set $\mathcal Q=\bigcup_{g\in\mathcal P}G_g$. Each patch receives an equal share of its group weight as defined in \cref{eq:query_weight}. For groups outside $\mathcal P$, removal scoring uses the full visual source sequence and the native attention projections of block $\ell+1$. For groups in $\mathcal P$, the SEC removal weight is set to zero, following the main-paper query-group convention. These groups remain eligible for selection through their relevance and their coverage of other sources.

\paragraph{Constructing the local graph.}
Group features $z_g$ are concatenated in native patch order and normalized for cosine similarity. For a group at grid coordinates $(x_g,y_g)$, the neighborhood is
\begin{equation}
\mathcal N_r(g)=
\left\{j:\max(|x_g-x_j|,|y_g-y_j|)\leq r\right\}.
\label{supp:eq:neighborhood}
\end{equation}
Only valid grid locations contribute at image boundaries. We set
$C_{gj}=\max(0,\cos(z_g,z_j))$ for neighbors, $C_{gg}=1$, and all other entries to zero. Each candidate can therefore cover itself and at most $(2r+1)^2-1$ neighboring groups.

\begin{algorithm}[t]
\caption{Spatial Evidence Coverage (SEC)}
\label{alg:sec}
\begin{algorithmic}[1]
\Require $M$ groups, integer $1\leq K\leq M$, scores $p,R$, local affinities $C$, weight $\lambda\geq0$.
\Ensure $K$ retained group indices in original order.
\If{$K=M$}
    \State \Return $(1,\ldots,M)$
\EndIf
\State $S\gets\varnothing$, $c_j\gets0$ for every $j$
\While{$|S|<K$}
    \For{each $g\notin S$}
        \State $H_g\gets\sum_{j\in\mathcal N_r(g)}
        R_j[C_{gj}-c_j]_+$
    \EndFor
    \State $g^\star\gets\arg\max_{g\notin S}(p_g+\lambda H_g)$
    \State Resolve ties by the smallest original index
    \State $S\gets S\cup\{g^\star\}$
    \For{each $j\in\mathcal N_r(g^\star)$}
        \State $c_j\gets\max(c_j,C_{g^\star j})$
    \EndFor
\EndWhile
\State \Return the indices in $S$ sorted in original order
\end{algorithmic}
\end{algorithm}

\paragraph{Selection and budget handling.}
\Cref{alg:sec} starts with zero coverage and selects the largest joint marginal gain. Both $p$ and $R$ remain fixed throughout this process, while $c_j$ records the best current representative of source $j$. The implementation masks selected candidates before the next maximization and uses original index order to resolve ties. At $r=0$, the objective reduces to $\sum_{g\in S}(p_g+\lambda R_g)$, so selection is equivalent to ranking this combined score. At $\lambda=0$, relevance alone determines the retained groups. At full budget, the inference path skips removal scoring and returns every group. For all other budgets, the loop fills exactly $K$ slots, including when the remaining coverage gains are zero.

\paragraph{Efficient realization.}
The graph stores at most $M(2r+1)^2$ candidate--source edges. After selecting $g$, coverage changes only within $\mathcal N_r(g)$, so only candidates whose neighborhoods intersect this region need updated coverage gains. On a square grid, they lie within radius $2r$ of $g$. This gives an exact local update of the same marginal-gain rule. Attention readout statistics are evaluated in chunks with FP32 accumulation. Once the set is selected, all patches in its groups are gathered after the full forward pass of block $\ell+1$, and the shortened sequence continues through blocks $\ell+2,\ldots,L$. The same indices preserve original positions and align auxiliary visual features.

\subsection{Termination and Approximation Guarantee}
\label{supp:convergence}

We establish the properties of SEC for fixed scores and affinities. Let $\mathcal G=\{1,\ldots,M\}$ denote the candidate groups, with $p_g\geq0$, $R_j\geq0$, $\lambda\geq0$, and $0\leq C_{gj}\leq1$. Define
\begin{equation}
\begin{aligned}
c_j(S)&=\max_{g\in S}C_{gj},
\qquad c_j(\varnothing)=0,\\
F(S)&=\sum_{g\in S}p_g+\lambda\sum_j R_jc_j(S).
\end{aligned}
\label{supp:eq:objective}
\end{equation}
The spatial mask is included in the fixed matrix $C$. The zero weights assigned to query groups satisfy the same nonnegativity assumptions.

\paragraph{Monotonicity and diminishing returns.}
For an unselected group $g$, its marginal gain is
\begin{equation}
\delta_g(S)=F(S\cup\{g\})-F(S)
=p_g+\lambda\sum_jR_j[C_{gj}-c_j(S)]_+.
\label{supp:eq:gain}
\end{equation}
Every term is nonnegative, so $F$ is monotone. If $A\subseteq B$, then $c_j(A)\leq c_j(B)$ for every $j$. Consequently, for $g\notin B$,
\begin{equation}
\delta_g(A)\geq\delta_g(B).
\label{supp:eq:diminishing}
\end{equation}
Thus $F$ is a normalized monotone submodular function. Spatial masking and zero removal weights preserve this property.

\paragraph{Finite termination.}
SEC initializes $S_0=\varnothing$ and adds one previously unselected group per iteration. Inductively, $|S_t|=t$ and
$c_j(S_{t+1})=\max(c_j(S_t),C_{g_tj})$.
For $1\leq K<M$, a feasible candidate exists at every iteration $t<K$, so the iterative branch terminates after exactly $K$ additions. When $K=M$, the algorithm directly returns all groups, yielding the full-set optimum. Along the iterative branch,
\begin{equation}
0=F(S_0)\leq F(S_t)\leq 1+\lambda\sum_jR_j,
\label{supp:eq:bounded}
\end{equation}
where $\sum_gp_g=1$ follows from the softmax. The coverage values increase monotonically, and the selected marginal gains form a nonincreasing sequence by \cref{supp:eq:diminishing}. If all coverage gains vanish, SEC continues by relevance ranking until the budget is filled.

\paragraph{Approximation guarantee.}
Let $S^\star$ maximize $F$ subject to $|S|\leq K$, and let $g_t$ maximize \cref{supp:eq:gain} over $\mathcal G\setminus S_t$. Monotonicity and diminishing returns give
\begin{equation}
\begin{aligned}
F(S^\star)-F(S_t)
&\leq \sum_{g\in S^\star\setminus S_t}\delta_g(S_t)\\
&\leq K\,\delta_{g_t}(S_t).
\end{aligned}
\label{supp:eq:optimality_gap}
\end{equation}
Since $F(S_{t+1})-F(S_t)=\delta_{g_t}(S_t)$, the residual gap contracts by a factor of at most $1-1/K$ per iteration. Starting from $F(S_0)=0$ yields
\begin{equation}
\begin{aligned}
F(S_K)
&\geq \left[1-\left(1-\frac{1}{K}\right)^K\right]F(S^\star)\\
&\geq (1-1/e)F(S^\star).
\end{aligned}
\label{supp:eq:guarantee}
\end{equation}
This recovers the classical cardinality-constrained submodular guarantee~\citep{nemhauser1978submodular}. It applies to the fixed layer-wise relevance--coverage objective. The relationship between this objective and final VQA accuracy is evaluated empirically.

\subsection{Comparison with Coverage-Based Pruning}
\label{supp:coverage_comparison}

CoverPruner~\citep{zhu2026coverage} uses query-weighted coverage in the projector output space, with demand estimated by a first-decoder-layer attention probe. CoIn~\citep{du2026coin} combines feature-norm saliency and visual--textual alignment with global log-determinant coverage.

SEC applies best-representative coverage to complete merger groups inside the vision encoder, combining direct semantic relevance with removal-sensitive source weights. Its local graph restricts representation to nearby, feature-similar groups, preserving spatial distinctions between distant instances. Removal sensitivity further captures a source group's influence on question-relevant readouts, including contextual contributions with weak direct text alignment.

\section{Additional Experiments}
\label{supp:experiments}

\subsection{Experimental Settings}
\label{supp:configuration}

We follow the main-paper zero-shot evaluation protocol using Qwen3-VL-8B-Instruct with BF16 inference on NVIDIA H200 NVL GPUs. Unless otherwise specified, we prune 80.0\% of the visual tokens and set $\tau=\lambda=r=1$ and $K_q=K$. For sensitivity analysis, we vary the parameter under study and evaluate pruning ratios of 70.0\%, 80.0\%, and 90.0\%.

We adopt a one-based indexing convention for all ViT blocks. Semantic relevance and local affinities are computed from the output of block $\ell=17$, whereas query-conditioned removal sensitivity is estimated using the native Q/K/V of block $\ell+1=18$. The selected groups are collected after the complete forward pass of block 18, and the resulting shortened sequence is then fed into block 19. Accordingly, \cref{fig:supp_removal} shows the block-18 reference maps and block-19 responses, with block 27 being the final visual block in this example. The corresponding settings are summarized in \cref{tab:supp_settings}.

\begin{table}[t]
\centering
\caption{Evaluation settings and default SEC parameters. The upper block records the evaluation configuration. The lower block lists the SEC parameters.}
\label{tab:supp_settings}
\footnotesize
\setlength{\tabcolsep}{3pt}
\renewcommand{\arraystretch}{1.04}
\begin{tabular}{@{}p{0.47\columnwidth}p{0.48\columnwidth}@{}}
\toprule
\textbf{Setting} & \textbf{Value}\\
\midrule
Primary backbone & Qwen3-VL-8B-Instruct\\
Relevance / affinity features & Block 17 output\\
Removal sensitivity & Block 18 Q/K/V\\
Gather location & After block 18\\
Default pruning / retention & 80.0\% / 20.0\%\\
Shared-backbone pruning ratios & 70.0\%, 80.0\%, 90.0\%\\
Group size & $2\times2$ patches\\
Query-group budget & $K_q=|\mathcal P|=K$\\
Maximum image area & $2048^2$ pixels\\
Aspect ratio & Preserved\\
Decoding & Greedy, up to 32 tokens\\
Inference precision & BF16\\
Hardware & NVIDIA H200 NVL\\
Software & PyTorch 2.14.1, CUDA 12.6\\
\midrule
Relevance temperature $\tau$ & 1.0\\
Coverage weight $\lambda$ & 1.0\\
Local radius $r$ & 1 group-grid step\\
Query budget ratio $K_q/K$ & 1.0\\
Neighborhood size & Up to $3\times3$ groups\\
\bottomrule
\end{tabular}
\end{table}




\paragraph{Inference Configuration.}
The standard configuration uses one view per image, with resizing and decoding settings given in \cref{tab:supp_settings}. For a view containing $M$ groups and a requested retention fraction $\eta\in(0,1]$, the implementation retains
$K=\max(1,\operatorname{round}(\eta M))$ groups.
Thus, a pruning ratio of $p$ corresponds to $\eta=1-p$. Retaining $K$ complete groups preserves $4K$ pre-merger patches for Qwen3-VL and yields $K$ merged visual tokens. The token count varies with image aspect ratio and grid rounding. In \cref{tab:three_dataset_results}, RSPrune uses 80\% pruning on XLRS-Bench and LRS-VQA and 70\% on MME-RealWorld-RS. The shared-backbone comparison in \cref{tab:three_benchmark_pruning} evaluates all three benchmarks at each of the three pruning ratios.

\paragraph{Evaluation Metrics.}
Accuracy metrics follow the main paper. For XLRS-Bench, Perception and Reasoning are unweighted means over 8 and 5 subtasks, respectively, while Avg.\ averages all 13 subtasks. For LRS-VQA, Avg.\ averages the overall accuracies of FAIR, GLH-Bridge, and STAR. For MME-RealWorld-RS, it averages position, color, and counting accuracy. The three-dataset average equally weights the three benchmark averages.

\paragraph{Efficiency Accounting.}
Latency is measured as the mean per-sample wall-clock time from visual encoding through answer decoding, excluding image preprocessing but including token scoring, selection, and gathering. Given $S$ evaluation samples, the average latency is computed as
\begin{equation}
    T_{\mathrm{avg}} =
    \frac{1}{S}\sum_{s=1}^{S} T_s,
\end{equation}
where $T_s$ denotes the end-to-end inference time for sample $s$.

We report partial analytical FLOPs estimates based on observed token counts and operator shapes. The total computational cost per sample is decomposed as
\begin{equation}
    F_{\mathrm{total}} =
    F_{\mathrm{vision}} +
    F_{\mathrm{merge}} +
    F_{\mathrm{prune}} +
    F_{\mathrm{LM}},
\end{equation}
covering visual encoding, feature merging, pruning operations, and language-model prefilling and decoding, respectively. For a matrix multiplication between tensors of shapes $[B,m,k]$ and $[B,k,n]$, the FLOPs are calculated as
\begin{equation}
    F_{\mathrm{matmul}} = 2Bmkn,
\end{equation}
where each multiply--accumulate (MAC) is counted as two FLOPs. In particular, the two matrix multiplications in dense self-attention, $QK^\top$ and $AV$, contribute
\begin{equation}
    F_{\mathrm{attn}} = 4BN^2d,
\end{equation}
where $N$ is the sequence length and $d$ is the hidden dimension. FLOPs are accumulated using the actual operator shapes at each stage, accounting for the corresponding sequence lengths after pruning. The reported per-sample computational cost is converted to TFLOPs as
\begin{equation}
    \mathrm{TFLOPs} =
    \frac{F_{\mathrm{total}}}{10^{12}}.
\end{equation}
These values represent partial analytical estimates of the specified computational operators rather than hardware-counter measurements.

\subsection{Sensitivity Analysis}
\label{supp:parameters}
\label{supp:parameter_protocol}

We vary the coverage weight $\lambda$, query budget ratio $K_q/K$, and neighborhood radius $r$ on XLRS-Bench at 70.0\%, 80.0\%, and 90.0\% pruning. Each sweep changes one parameter while fixing the other two to one, with $\tau=1$. All settings follow \cref{supp:configuration}: block-17 relevance and affinity features, block-18 removal scoring and gathering, aspect-ratio-preserving resizing, BF16 inference, and one view.

Rows marked $\dagger$ denote the default $(\lambda,r,K_q/K)=(1,1,1)$, with the corresponding results reported in the main paper. All rows use the same evaluation set, layer configuration, and metric definitions. The best and second-best accuracies are highlighted at each pruning ratio, including the default. Accuracies and TFLOPs are rounded to one decimal; parameter values retain their tested precision.

\paragraph{Coverage weight.}
\label{supp:lambda}

The weight $\lambda$ balances direct relevance and removal-weighted coverage. At $\lambda=0$, SEC ranks groups by semantic relevance, corresponding to Text-Cos in \cref{tab:ablation_transposed}. In \cref{tab:supp_lambda}, $\lambda=1$ gives the highest Avg.\ at all three pruning ratios; at 80.0\% pruning, it improves Avg.\ from 48.5\% to 50.8\% over relevance alone. Increasing the weight beyond one yields no consistent benefit, indicating that source influence is most useful when balanced with the question focus. The query and retention budgets stay fixed throughout this sweep, and the reported TFLOPs are unchanged at one-decimal precision.
\begin{table}[!t]
\centering
\caption{Effect of $\lambda$ with $r=K_q/K=1$. Blue and light blue denote the best and second-best accuracies at each pruning ratio, including the default. Default rows ($\dagger$) follow \cref{supp:parameter_protocol}.}
\label{tab:supp_lambda}
\footnotesize
\setlength{\tabcolsep}{3pt}
\renewcommand{\arraystretch}{1.04}
\begin{tabular*}{\columnwidth}{@{\extracolsep{\fill}}lcccc@{}}
\toprule
$\lambda$ & \textbf{Perception} & \textbf{Reasoning} & \textbf{Avg.} & \textbf{TFLOPs} \\
\midrule
\rowcolor{gray!10}
\multicolumn{5}{c}{\textbf{Pruning Ratio: 70.0\%}} \\
0.0 & 43.7 & \best{58.5} & 49.4 & 51.5 \\
0.25 & \second{44.9} & 57.9 & \second{49.9} & 51.5 \\
0.5 & 44.7 & \second{58.3} & \second{49.9} & 51.5 \\
1.0$^\dagger$ & \best{45.3} & \best{58.5} & \best{50.4} & 51.5 \\
2.0 & 44.5 & 57.1 & 49.3 & 51.5 \\
4.0 & 44.5 & 57.9 & 49.6 & 51.5 \\
\midrule
\rowcolor{gray!10}
\multicolumn{5}{c}{\textbf{Pruning Ratio: 80.0\%}} \\
0.0 & 42.3 & \best{58.6} & 48.5 & 45.2 \\
0.25 & 44.0 & 57.2 & 49.1 & 45.2 \\
0.5 & \second{44.7} & 57.9 & \second{49.8} & 45.2 \\
1.0$^\dagger$ & \best{46.0} & \second{58.5} & \best{50.8} & 45.2 \\
2.0 & 43.9 & 57.3 & 49.1 & 45.2 \\
4.0 & 43.7 & 57.5 & 49.0 & 45.2\\
\midrule
\rowcolor{gray!10}
\multicolumn{5}{c}{\textbf{Pruning Ratio: 90.0\%}} \\
0.0 & 41.1 & 56.7 & 47.1 & 39.1 \\
0.25 & \second{43.9} & 57.3 & \second{49.1} & 39.1 \\
0.5 & 43.1 & \second{58.1} & 48.9 & 39.1 \\
1.0$^\dagger$ & \best{44.4} & \best{58.5} & \best{49.8} & 39.1 \\
2.0 & 43.7 & 57.5 & 49.0 & 39.1 \\
4.0 & 43.3 & 56.9 & 48.5 & 39.1 \\
\bottomrule
\end{tabular*}
\end{table}

\paragraph{Query budget ratio.}
\label{supp:query_budget}

The requested ratio $\alpha$ sets the number of query groups as
\begin{equation}
K_q=\max\!\left(1,\min\!\left(M,\operatorname{round}(\alpha K)\right)\right),
\label{supp:eq:query_budget}
\end{equation}
where $M$ is the number of candidate merger groups. The retained-group budget remains $K$. We use the top $K_q$ relevance groups to form $\mathcal P$ and normalize the group weights over $\mathcal P$. Each patch in $\mathcal Q$ receives its share of the group weight according to \cref{eq:query_weight}. Increasing $K_q$ therefore broadens the monitored readouts and the set of query groups assigned zero removal weight.

\begin{figure*}[!t]
    \centering
    \includegraphics[width=1.00\textwidth,height=1.00\textheight,keepaspectratio]{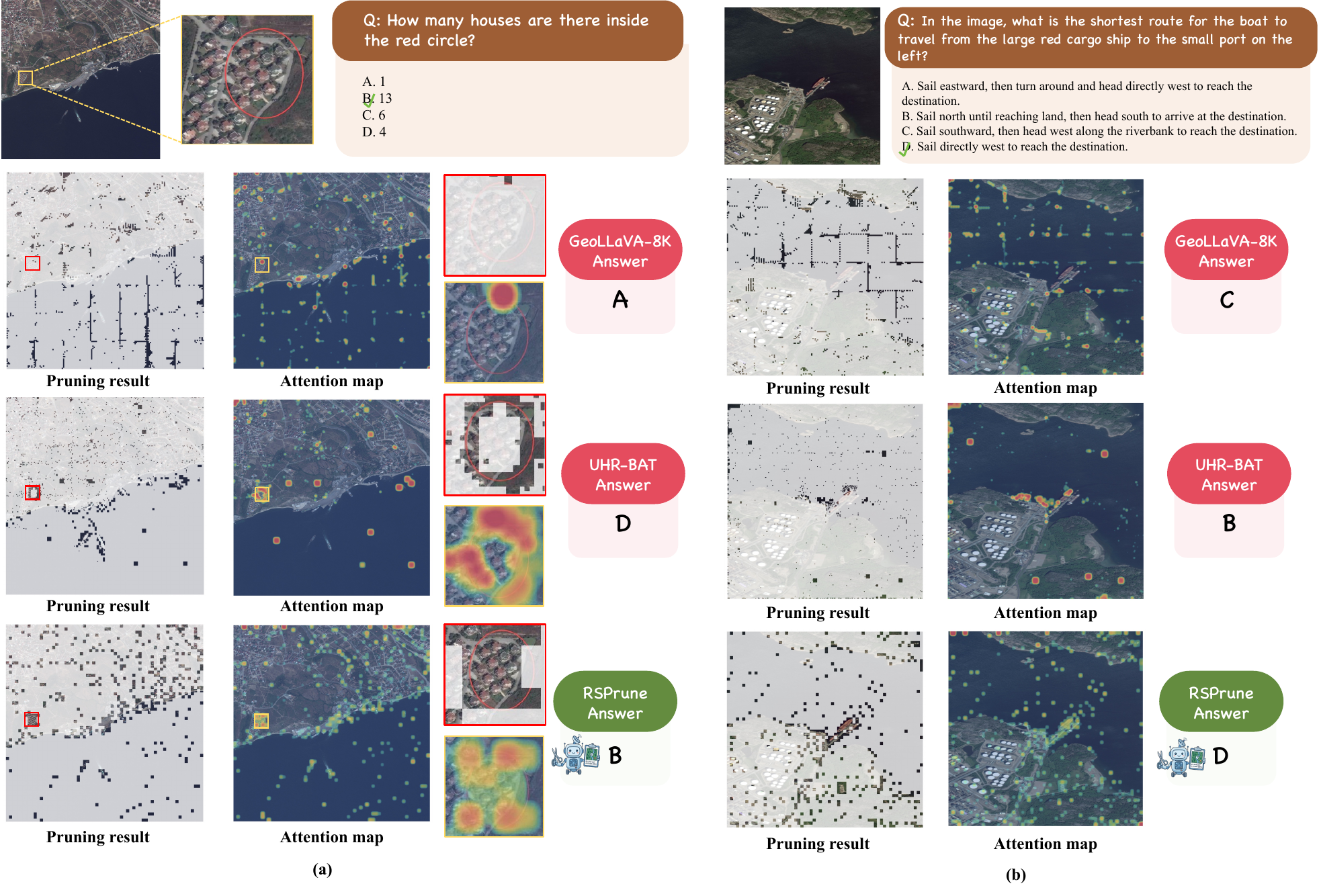}
    \caption{Qualitative comparison of visual token pruning for UHR remote sensing VQA on (a) region counting and (b) shortest-route reasoning. Each panel shows the image, question, and reference answer above the token-selection results, attention maps, and predictions of GeoLLaVA-8K, UHR-BAT, and RSPrune (top to bottom). Red- and yellow-bordered insets in (a) enlarge the token-selection and attention views of the queried region, respectively.}
    \label{fig:supp_comparison}
\end{figure*}

\Cref{tab:supp_query} shows that $K_q/K=1$ gives the highest Avg.\ at each pruning ratio. At 90.0\% pruning, using half as many query groups reaches 49.4\%, compared with 49.8\% at the default, while increasing the ratio to 1.5 yields 49.2\%. More queries broaden the monitored readouts but also introduce less-aligned groups and enlarge the set assigned zero removal weight. The resulting trade-off depends on the quality of the monitored evidence, so accuracy does not increase monotonically with $K_q$. Changing $K_q$ adjusts removal-scoring work while keeping the final retention budget $K$ fixed.
\begin{table}[!t]
\centering
\caption{Effect of $K_q/K$ with $\lambda=r=1$. Blue and light blue denote the best and second-best accuracies at each pruning ratio, including the default. Default rows ($\dagger$) follow \cref{supp:parameter_protocol}.}
\label{tab:supp_query}
\footnotesize
\setlength{\tabcolsep}{3pt}
\renewcommand{\arraystretch}{1.04}
\begin{tabular*}{\columnwidth}{@{\extracolsep{\fill}}lcccc@{}}
\toprule
$K_q/K$ & \textbf{Perception} & \textbf{Reasoning} & \textbf{Avg.} & \textbf{TFLOPs} \\
\midrule
\rowcolor{gray!10}
\multicolumn{5}{c}{\textbf{Pruning Ratio: 70.0\%}} \\
0.25 & \second{45.0} & \second{57.9} & \second{50.0} & 52.6 \\
0.5 & 44.9 & 57.4 & 49.7 & 52.7 \\
0.75 & 44.7 & \second{57.9} & 49.8 & 52.8 \\
1.0$^\dagger$ & \best{45.3} & \best{58.5} & \best{50.4} & 51.5 \\
1.25 & 44.8 & 57.5 & 49.7 & 53.1 \\
1.5 & 44.4 & \second{57.9} & 49.6 & 53.3 \\
\midrule
\rowcolor{gray!10}
\multicolumn{5}{c}{\textbf{Pruning Ratio: 80.0\%}} \\
0.25 & 43.8 & 57.1 & 48.9 & 46.4 \\
0.5 & 44.1 & 57.3 & 49.2 & 46.5 \\
0.75 & \second{44.4} & 57.2 & \second{49.3} & 46.6 \\
1.0$^\dagger$ & \best{46.0} & \best{58.5} & \best{50.8} & 45.2 \\
1.25 & 43.0 & \second{57.9} & 48.7 & 46.8 \\
1.5 & 43.6 & 57.3 & 48.9 & 46.9 \\
\midrule
\rowcolor{gray!10}
\multicolumn{5}{c}{\textbf{Pruning Ratio: 90.0\%}} \\
0.25 & 43.9 & 56.7 & 48.8 & 40.6 \\
0.5 & \second{44.3} & 57.5 & \second{49.4} & 40.7 \\
0.75 & 43.8 & 56.5 & 48.7 & 40.7 \\
1.0$^\dagger$ & \best{44.4} & \best{58.5} & \best{49.8} & 39.1 \\
1.25 & 43.7 & 57.1 & 48.9 & 40.8 \\
1.5 & 43.6 & \second{58.3} & 49.2 & 40.9 \\
\bottomrule
\end{tabular*}
\end{table}

\begin{table}[!t]
\centering
\caption{Effect of $r$ with $\lambda=K_q/K=1$. Blue and light blue denote the best and second-best accuracies at each pruning ratio, including the default. Default rows ($\dagger$) follow \cref{supp:parameter_protocol}.}
\label{tab:supp_radius}
\footnotesize
\setlength{\tabcolsep}{3pt}
\renewcommand{\arraystretch}{1.04}
\begin{tabular*}{\columnwidth}{@{\extracolsep{\fill}}lcccc@{}}
\toprule
$r$ & \textbf{Perception} & \textbf{Reasoning} & \textbf{Avg.} & \textbf{TFLOPs} \\
\midrule
\rowcolor{gray!10}
\multicolumn{5}{c}{\textbf{Pruning Ratio: 70.0\%}} \\
0 & 44.9 & 58.1 & 50.0 & 51.5 \\
1$^\dagger$ & \second{45.3} & \second{58.5} & \second{50.4} & 51.5 \\
2 & \best{45.6} & \best{58.7} & \best{50.6} & 51.5 \\
3 & 44.5 & 57.9 & 49.7 & 51.5 \\
4 & 45.2 & 58.1 & 50.1 & 51.5 \\
\midrule
\rowcolor{gray!10}
\multicolumn{5}{c}{\textbf{Pruning Ratio: 80.0\%}} \\
0 & \second{44.7} & 57.8 & \second{49.8} & 45.2\\
1$^\dagger$ & \best{46.0} & \best{58.5} & \best{50.8} & 45.2 \\
2 & 44.5 & \second{58.2} & \second{49.8} & 45.2 \\
3 & 44.0 & 57.7 & 49.3 & 45.2 \\
4 & 44.3 & 56.9 & 49.2 & 45.2 \\
\midrule
\rowcolor{gray!10}
\multicolumn{5}{c}{\textbf{Pruning Ratio: 90.0\%}} \\
0 & \best{44.5} & 57.3 & \second{49.4} & 39.1 \\
1$^\dagger$ & \second{44.4} & \second{58.5} & \best{49.8} & 39.1 \\
2 & 43.4 & 57.5 & 48.9 & 39.1 \\
3 & 43.8 & 57.2 & 48.9 & 39.1 \\
4 & 43.3 & \best{58.8} & 49.3 & 39.1 \\
\bottomrule
\end{tabular*}
\end{table}
\paragraph{Neighborhood radius.}
\label{supp:radius}

The radius controls which sources a selected group can represent. At $r=0$, each group covers itself, yielding the combined relevance--sensitivity ranking described in \cref{supp:procedure}. Increasing $r$ permits similar neighboring groups to share a representative.

\Cref{tab:supp_radius} shows that $r=1$ gives the highest Avg.\ at 80.0\% and 90.0\% pruning, while $r=2$ performs best at 70.0\%. A wider neighborhood permits more groups to share a representative, but can also reduce the distinction between nearby instances. At 90.0\% pruning, $r=4$ reaches 58.8\% reasoning accuracy, while perception falls to 43.3\% and Avg.\ to 49.3\%, compared with 44.4\% and 49.8\% at $r=1$. This supports a small local neighborhood as a balanced default. The retained sequence length is fixed across radii; changes in graph computation do not affect the reported total TFLOPs at one-decimal precision.

\subsection{Qualitative Comparison with UHR Token Pruning Methods}
\label{supp:qualitative_comparison}

\Cref{fig:supp_comparison} compares compressed visual evidence and attention distributions for region counting in panel (a) and shortest-route reasoning in panel (b). Both examples require locating the query referents while preserving the spatial relations and complementary details needed to answer.

GeoLLaVA-8K~\citep{wang2025geollava} uses Anchored Token Selection to retain salient object tokens and aggregates similar background tokens after visual encoding. Its compression decisions depend on visual redundancy and saliency, without conditioning the retained set on the current question. The displayed selections remain dispersed across the scene and provide limited coverage of the required evidence. Visual similarity alone does not determine task redundancy: similar houses can represent distinct counting instances, while homogeneous water can encode the spatial extent of a feasible route. Aggregation may preserve scene categories while weakening these distinctions.

UHR-BAT~\citep{dang2026uhrbat} introduces query-guided attention and region-wise preserve-and-merge, aligning importance across scales to allocate a fixed token budget. It selects and merges tokens after visual encoding. In \cref{fig:supp_comparison}, its attention emphasizes the red-circle vicinity in panel (a) and the vessel--berth area in panel (b). These cues identify the query referents, but the required evidence extends to the enclosed houses and the surrounding land--water geometry. Transferring coarse attention priorities across scales can maintain this concentration, while pooling less-attended regional features can attenuate instance multiplicity and fine boundary structure. Consequently, semantic localization can be accurate even when the retained evidence incompletely describes the spatial configuration required for reasoning.

RSPrune combines semantic focus with query-conditioned source influence and local coverage. The relevance term $p_g$ identifies directly aligned groups, while $R_j$ allows contextual groups to affect selection through their influence on the monitored readouts. SEC accumulates this demand across spatially distributed sources and reduces the marginal benefit of representing evidence that is already covered. The local affinity constraint further prevents distant instances or separated shoreline segments from representing each other. In \cref{fig:supp_comparison}, RSPrune correctly identifies 13 houses inside the circle and the direct westward route to the port. The counting example illustrates how retaining evidence from several houses can support a correct answer in this scene. Across MME-RealWorld-RS, RSPrune improves counting accuracy over the unpruned backbone at all three ratios, although it remains below 30\%, as shown in \cref{tab:three_benchmark_pruning}. The local coverage rule can assign similar neighboring houses to the same representative.



\clearpage
{
    \small
    \bibliographystyle{ieeenat_fullname}
    \bibliography{main}
}

\end{document}